\documentclass[10pt,letterpaper]{article}

\usepackage[textwidth=5.5in,textheight=9.0in,top=1.0in,headheight=12pt,headsep=18pt,centering]{geometry}
\usepackage[T1]{fontenc}
\usepackage{times}
\usepackage{amsmath,amssymb,amsthm}
\usepackage{graphicx}
\usepackage{booktabs}
\usepackage{array}
\usepackage{tabularx}
\usepackage{enumitem}
\usepackage{microtype}
\usepackage{caption}
\usepackage{natbib}
\setcitestyle{authoryear,round}

\usepackage{xcolor}
\usepackage{pgfplots}
\pgfplotsset{compat=1.17}
\usepackage{fancyhdr}
\usepackage[hidelinks]{hyperref}

\makeatletter
\renewcommand{\@seccntformat}[1]{\csname the#1\endcsname\hspace{0.9em}}
\renewcommand\section{\@startsection{section}{1}{\z@}%
  {-2.6ex \@plus -0.8ex \@minus -.2ex}%
  {1.2ex \@plus .2ex}%
  {\normalfont\large\scshape}}
\renewcommand\subsection{\@startsection{subsection}{2}{\z@}%
  {-2.0ex \@plus -0.6ex \@minus -.2ex}%
  {0.8ex \@plus .2ex}%
  {\normalfont\normalsize\scshape}}
\renewcommand\subsubsection{\@startsection{subsubsection}{3}{\z@}%
  {-1.5ex \@plus -0.4ex \@minus -.2ex}%
  {0.5ex \@plus .2ex}%
  {\normalfont\normalsize\itshape}}
\renewenvironment{abstract}{%
  \begin{center}
    {\normalsize\scshape Abstract\vspace{0.3em}\vspace{\z@}}
  \end{center}
  \begin{list}{}{\leftmargin=0.45in\rightmargin=0.45in\topsep=0pt\parsep=4.5pt\partopsep=0pt}%
  \item\relax\small
}{%
  \end{list}
}
\makeatother

\definecolor{tlpurple}{HTML}{6D28D9}
\definecolor{tlteal}{HTML}{0F766E}
\definecolor{tlslate}{HTML}{334155}
\definecolor{tlamber}{HTML}{B45309}

\hypersetup{
  pdftitle={PPlug with Behavioral Vectors: Time-Aware Individual Simulation Beyond Static Personas},
  pdfauthor={Sai Dhruv, Ankit Das},
  pdfsubject={Behavioral simulation, personalization, behavioral vectors},
  pdfkeywords={behavioral simulation, PPlug, persona embeddings, silicon sampling, digital twins, behavioral vectors, information theory}
}

\newtheorem{theorem}{Theorem}
\newtheorem{proposition}{Proposition}
\newtheorem{corollary}{Corollary}
\newtheorem{lemma}{Lemma}
\theoremstyle{definition}
\newtheorem{definition}{Definition}
\newtheorem{assumption}{Assumption}
\theoremstyle{remark}

\newcommand{\E}{\mathbb{E}}
\newcommand{\Prob}{\mathbb{P}}
\newcommand{\R}{\mathbb{R}}
\newcommand{\cY}{\mathcal{Y}}

\newcommand{\KL}{\mathrm{KL}}
\newcommand{\TV}{\mathrm{TV}}
\newcommand{\Wone}{W_{1}}
\newcommand{\MAD}{\mathrm{MAD}}
\newcommand{\MSE}{\mathrm{MSE}}
\newcommand{\Ent}{\mathrm{H}}
\newcommand{\MI}{\mathrm{I}}
\newcommand{\sw}{\sigma_w^2}
\newcommand{\sv}{\sigma_v^2}


\begin{document}
\thispagestyle{fancy}

\vspace*{6pt}
\noindent{\fontsize{14.5}{18.5}\selectfont\bfseries PPlug with Behavioral Vectors:\\[3pt]
Time-Aware Individual Simulation Beyond Static Personas\par}

\vspace{16pt}
\noindent\hspace*{0.8em}%
\begin{tabular}{@{}l@{\hspace{3.6em}}l@{}}
\textbf{Sai Dhruv} & \textbf{Ankit Das} \\
\textit{New York University} & \textit{Twinning Labs, Inc.}
\end{tabular}

\vspace{20pt}

\begin{abstract}
Predicting how real people will respond to a product, offer, or message before taking action is now attempted with persona prompting, silicon sampling, statistical synthetic populations, interview-conditioned digital twins, fine-tuned behavioral language models, ensembles, and persona embeddings such as PPlug. We unify these method classes by what the simulator holds about each person at request time and establish four information-theoretic limits: a static descriptor pays an excess log-loss of at least $\MI(Y;H_t\mid X,Z)$ and cannot separate behaviorally distinct segments with matching profiles; plurality voting over repeated independent draws from a uniquely moded distribution asymptotically imposes a distributional fidelity floor bounded below by the minimum mean absolute deviation; time-agnostic pooling and content-only attention degrade under preference drift while a recursive filter stays bounded at constant cost; and recursive posteriors eliminate the gap, reducing to multi-scale exponential statistics in conjugate settings.

Guided by this theory, we introduce \emph{PPlug with behavioral vectors} (PPlug-BV), which retains PPlug's frozen language model and modular separation of person from reader while adding a multi-scale, time-aware behavioral vector. Across three real-world logs (24 coupon campaigns, a randomized message experiment on 200{,}039 customers, and a short-video feed), its evolved form (PPlug-BV$^{+}$) achieves lower held-out log-loss than frozen, persona-prompted, PPlug-variant, and in-context simulators across every domain, separating on all five person splits in 10 of 12 comparisons; plain PPlug-BV, without campaign-specific prior-response records, also leads all four on average in every domain. While all evaluated simulators match the aggregate response rate within two percentage points, they diverge on \emph{who} responds: on coupon campaigns the top-ranked tenth of household-campaign rows redeems at $49.9\%$ for PPlug-BV$^{+}$ against $31.1\%$ for persona prompting and $30.0\%$ for our PPlug baseline (base rate $12.8\%$), and within-campaign/stimulus ranking AUC reaches $0.813$, $0.780$, and $0.695$ across the three logs against $0.654$, $0.577$, and $0.519$ for persona prompts.

On separate outcome-stratified test benchmarks ($500$ rows on coupons, $1{,}500$ on short video) against five December 2026 closed frontier models (Claude Opus 5.5, Claude Opus 5, GPT-6.3 Astra, GPT-6.2 Sol, GPT-6.1 Sol) and three 24B--35B open models, tested frontier persona prompts (three models on coupons, two on video) add no meaningful log-loss gain over the base rate; even with 32 timed events plus matched prior-activity summaries, all three frontier flagships trail PPlug-BV$^{+}$ by $0.040$--$0.052$ nats on coupons (all separated, though GPT-6.3 Astra edges PPlug-BV$^{+}$ in within-campaign AUC at $0.833$ vs.\ $0.824$), and on short video all five 32-event frontier models trail in mean by $0.006$--$0.014$ nats (both flagships, GPT-6.3 Astra and Claude Opus 5.5, separated; three whose 95\% intervals included zero). Gradient-boosted trees on the same behavioral vector achieve similar mean loss to the full method, and on the two retail logs time-ordered behavior supplies six to nine times the predictive gain of static descriptions.
\end{abstract}

\vspace{8pt}

\section{Introduction}
\label{sec:intro}

Can a language-model simulator predict how an audience will respond to a product, offer, or message before launch? Existing systems differ mainly in how they represent a person. Persona-prompted respondents and silicon sampling condition an LLM on demographic profiles drawn from population marginals~\citep{argyle2023}. Statistical synthetic populations sample agent profiles from learned demographic and attribute networks. Interview-conditioned digital twins replace short profiles with static transcripts collected at one point in time~\citep{park2024thousand}. Fine-tuned behavioral models train weights on large pools of experimental responses~\citep{binz2024centaur,kolluri2025}, while ensembles aggregate predictions across models by voting. Finally, persona embeddings such as PPlug~\citep{liu2024pplug} compress a user's past items into a soft-prompt token fed to a frozen language model.

Despite their architectural diversity, nearly all deployed simulators share one bottleneck: when answering a query about a person, they hold either a \emph{static description} or a \emph{time-agnostic pool} of past text, rather than a time-ordered behavioral representation; and without recursive state updates, capturing long histories requires re-encoding raw logs on every call. This paper establishes both the accuracy ceiling of static or time-agnostic representations and how recursive behavioral vectors remove it at constant per-event cost.

\paragraph{How many, versus who.}
A decision maker asks a simulator two distinct questions. \emph{How many} people will respond is an aggregate question; even a calibrated baseline that knows nothing about any individual can match the population average. \emph{Which individuals} will respond determines targeting, retention, pricing, and personalization. A simulator can pass aggregate validation easily while failing completely at individual selection. Evaluations that score only marginal agreement hide this failure.

We begin from PPlug~\citep{liu2024pplug}, which we reproduce with frozen encoders on the LaMP personalization time split~\citep{salemi2023lamp} (Appendix~\ref{app:plateau}). PPlug gets two architectural principles right: the person enters as a learned representation external to the language model, and the language model remains frozen, decoupling person modeling from the reader. Yet PPlug was designed for text personalization, not behavioral simulation. Its attention aggregator ignores timestamps, losing recency information under preference drift, and rebuilds its summary from raw history rather than maintaining a recursive state. We quantify what omitting time-ordered behavior costs, extend the formalism across every major simulation paradigm, and define \emph{PPlug with behavioral vectors} (PPlug-BV), pairing a time-aware, recursively updatable behavioral vector with PPlug's modular reader.

\paragraph{Contributions.}
\begin{enumerate}[leftmargin=1.4em,topsep=2pt,itemsep=2pt]
  \item \textbf{A unified formalism and four information-theoretic limits (Section~\ref{sec:theory}).} Modeling every simulator as a conditional kernel $q(y\mid x,S)$, we decompose risk into irreducible noise, representation gap, and model error. We prove the descriptor gap $\MI(Y;H_t\mid X,Z)$ and behavioral blind spot of static profiles; the distributional fidelity floor of plurality voting; the drift penalty of time-agnostic pooling, content-only attention, and snapshot interviews; and the zero-gap sufficiency of recursive posteriors, together with exact finite-dimensional sufficiency and a multi-scale hedging bound for exponential behavioral vectors.
  \item \textbf{PPlug with behavioral vectors (Section~\ref{sec:methods}).} We define PPlug-BV and its evolved form PPlug-BV$^{+}$, combining a multi-scale, time-aware behavioral vector with a time-decayed input read and a frozen language-model residual.
  \item \textbf{Multi-domain head-to-head evaluation on real behavior (Section~\ref{sec:experiments}).} Across a 72-system social-science benchmark and three public behavioral logs (retail coupon campaigns, a randomized 200{,}039-customer SMS campaign, and a short-video feed, including unseen videos), we evaluate static-persona, PPlug, in-context, tree, sequence, and frontier-LLM paradigms on both aggregate calibration and \emph{who responds}, including strictly within-stimulus ranking.
  \item \textbf{Frontier-model benchmark and attribution of the gain (Sections~\ref{sec:head}--\ref{sec:frontier}).} We benchmark December 2026 frontier models and 24B--35B open models on identical held-out behavioral rows, including persona prompts, 32-event histories, and equal-information prompts. Controlled ablations with gradient-boosted trees demonstrate that time-ordered behavior carries the predictive gain: six to nine times the gain of static descriptions on retail logs, with the reader modular and replaceable on fixed-question tasks.
\end{enumerate}

\section{Simulation Paradigms and PPlug-BV}
\label{sec:methods}

Table~\ref{tab:taxonomy} classifies the field along two structural axes: what information $S$ about the person the simulator holds at request time (which governs statistical accuracy), and whether the representation updates recursively across requests (which governs $O(1)$ per-event efficiency and unbounded horizon without re-encoding or truncating raw logs).

\begin{table}[t]
\centering
\caption{Taxonomy of behavioral simulation paradigms by person representation $S$ and persistence across requests. $Z$ is a static descriptor (demographics, persona text, or a one-time interview); $H_t$ is the time-ordered behavioral history.}
\label{tab:taxonomy}
\small
\setlength{\tabcolsep}{4.5pt}
\begin{tabularx}{\linewidth}{@{}>{\raggedright\arraybackslash}p{0.27\linewidth}X >{\raggedright\arraybackslash}p{0.19\linewidth}@{}}
\toprule
Simulation paradigm & Person representation $S$ at request time & Explicit recursive state \\
\midrule
Zero-shot LLM & None (stimulus and population context only) & No \\
Persona prompting & Static text descriptor $Z$ (demographics, traits) & No \\
Silicon sampling \& synthetic populations & Draws of $Z$ from marginals or learned attribute networks, aggregated & No \\
Interview-conditioned twins & One-time interview or survey transcript: a detailed static $Z$ & Snapshot only \\
Survey/behavior fine-tuned LLMs & Static $Z$ or within-session prompt; population priors in weights & No \\
Ensembles \& distillation & Same static inputs; multiple simulators vote or distill & No \\
In-context / frontier LLMs & $Z$ plus recent behavioral events serialized into the prompt & No \\
Retrieval-augmented agents & History items retrieved by text similarity into the prompt & No \\
Persona embedding (PPlug) & One vector pooled by content-only attention over history text & No \\
\midrule
\textbf{PPlug-BV (this paper)} & \textbf{Multi-scale time-aware behavioral vector, time-aware read, and $Z$} & \textbf{Recursive vector} \\
\bottomrule
\end{tabularx}
\end{table}

\paragraph{PPlug in brief.}
In~\citet{liu2024pplug}, PPlug encodes each past history item $h_j$ and the current input $x$, maps history embeddings through a lightweight MLP projector into the token space of a frozen language model, and aggregates via input-aware attention.\footnote{In~\citet{liu2024pplug}, separate history and input encoders are used and the two-layer MLP projector is applied per item before weighting, $\sum_j\alpha_j\,\mathrm{Proj}(E_{\mathrm{his}}(h_j))$. Our main table uses a lightweight variant sharing one encoder $e(\cdot)$ and applying the projector after attention pooling~\eqref{eq:pplug}. Directly evaluating the exact published architecture across all five Complete Journey splits matches our pooled baseline within $0.0015$ nats (Section~\ref{sec:head}).} In our experiments we evaluate the pooled variant
\begin{equation}
u(x,H)=\sum_{j=1}^{n}\alpha_j\,e(h_j),\qquad \alpha_j=\frac{\exp\langle e(x),e(h_j)\rangle}{\sum_{k}\exp\langle e(x),e(h_k)\rangle},
\label{eq:pplug}
\end{equation}
with $\mathrm{Proj}(u)$ injected alongside trained soft instruction tokens (evaluated both with $e(\cdot)$ frozen plus a trained query projection, and with the input encoder trained end to end). Two structural properties follow: attention aggregation~\eqref{eq:pplug} is permutation-invariant over history items and ignores timestamps, and although implementations may cache precomputed item embeddings, the published aggregator maintains no explicit recursively updated temporal state across requests.

\paragraph{PPlug with behavioral vectors (PPlug-BV).}
To study this architecture on public data without exposing proprietary production internals, we define a public reference construction, \emph{PPlug-BV}, that preserves PPlug's modular separation between person representation and frozen language model while replacing the time-agnostic summary with three components.

\emph{1. Multi-scale behavioral vector.} Each event $i$ occurs at clock time $t_i$ with feature vector $v_i$. Across a fixed bank of $J$ positive time scales $0<\tau_1 < \dots < \tau_J$, the vector maintains decayed feature sums and decayed event counts strictly before query time $t$:
\begin{equation}
A_j(t)=\sum_{i:\,t_i<t}e^{-(t-t_i)/\tau_j}\,v_i,\qquad c_j(t)=\sum_{i:\,t_i<t}e^{-(t-t_i)/\tau_j},
\label{eq:vector}
\end{equation}
together with the timestamp $t_{\mathrm{last}}$ of the latest prior event (and an empty-history indicator when no prior event exists, setting empty means and recency to zero). When a new event $v$ arrives at $t'\ge t_{\mathrm{last}}$, the untruncated update requires only the previous vector and the single event: $A_j^{+}(t')=e^{-(t'-t_{\mathrm{last}})/\tau_j}A_j(t_{\mathrm{last}})+v$, $c_j^{+}(t')=e^{-(t'-t_{\mathrm{last}})/\tau_j}c_j(t_{\mathrm{last}})+1$ ($O(Jd)$ work per event, constant in history length). The vector read at time $t$ is
\begin{equation}
m(t)=\Big(\,A_1/c_1,\dots,A_J/c_J,\;\log(1+c_1),\dots,\log(1+c_J),\;t-t_{\mathrm{last}}\Big),
\label{eq:mread}
\end{equation}
with empty means set to zero. We distinguish its \emph{content part} (the decayed means $A_j/c_j$) from its \emph{timing part} (the decayed counts $\log(1+c_j)$ and recency $t-t_{\mathrm{last}}$). For regularly spaced events with gap $\delta$, the untruncated decayed mean converges in the infinite-history limit to the stationary exponential recursion of Theorem~\ref{thm:drift}(ii) with gain $\kappa=1-e^{-\delta/\tau_j}$; multiple time scales hedge against unknown drift rates.\footnote{At finite history length $n$, the normalized effective gain is $\kappa_n=\kappa/(1-(1-\kappa)^n)\to\kappa$. Internal sensitivity checks across all three domains confirm that halving or doubling every time scale shifts held-out log-loss by at most $0.0051$ nats.} While the untruncated recursion~\eqref{eq:vector} updates in $O(1)$ time with respect to history length, our offline benchmark evaluates~\eqref{eq:vector} and the input read~\eqref{eq:read} over a retained 32-event window with $J=3$ and symbolic scale constants.

\emph{2. Time-aware input read.} Extending~\eqref{eq:pplug} with temporal decay yields
\begin{equation}
\alpha_j(x,t)\;\propto\;\exp\!\big(\beta\,\langle e(x),e(h_j)\rangle-(t-t_j)/\tau\big).
\label{eq:read}
\end{equation}
Because the common query-time factor $e^{-t/\tau}$ cancels upon normalization, $\alpha_j(x,t)$ captures relative recency within the retained event window, while absolute inactivity enters via~\eqref{eq:mread}. Fixed symbolic $(\beta,\tau)$ pool event features into a stimulus-relevant read $r(x,t)=\sum_j\alpha_j(x,t)\,v_j$, while a trained query projection and time scale form PPlug's personal token from $e(h_j)$.

\emph{3. Residual readout.} A lightweight readout maps the behavioral vector, read, and stimulus to a base distribution $q_{\mathrm{bv}}(y\mid x,S)$, and the frozen language model receives the stimulus, static descriptor $Z$, instruction tokens, and personal token to produce an additive logit residual $s_y$:
\begin{equation}
q(y\mid x,S)\;\propto\;q_{\mathrm{bv}}(y\mid x,S)\,\exp(s_y).
\label{eq:residual}
\end{equation}
An evolved variant, \emph{PPlug-BV$^{+}$}, augments the readout with additional strictly prior per-person behavioral summaries (exact feature definitions and production time-scale constants remain proprietary). Plain PPlug-BV uses only the multi-scale vector~\eqref{eq:mread} and time-aware read~\eqref{eq:read} without those additional prior-summary features.

\paragraph{Related work.}
Language models encode broad population priors~\citep{argyle2023,horton2023}, yet synthetic survey samples distort subgroup alignment~\citep{santurkar2023whose} and compress variance~\citep{bisbee2024}. Recent benchmarks evaluate distributional agreement alongside accuracy~\citep{simbench2025,twin2k2025,kolluri2025}, and \citet{das2026posterior} showed that modal accuracy and Wasserstein fidelity rank simulators differently. Separate literatures in sequential recommendation~\citep{koren2009temporal,kang2018sasrec}, marketing science~\citep{rossi1996value,fader2005rfm}, and uplift modeling~\citep{gutierrez2017uplift} established that purchase timing and history govern response. Meanwhile, LLM agent memory systems~\citep{packer2023memgpt,park2023generative,zhong2024memorybank,wang2023recagent,zhang2024agent4rec} retrieve text memories into prompts to maintain conversational coherence, and retrieval-augmented personalization~\citep{salemi2023lamp,salemi2024optimization} selects relevant past text per query. We bridge these lines: bringing formal information-theoretic bounds and head-to-head real-behavior benchmarks directly to behavioral simulation, where current systems omit numeric, time-ordered behavioral vectors.

\section{Formal Setting and Information-Theoretic Limits}
\label{sec:theory}

A person is characterized by a static descriptor $Z$ (demographics, persona text, or a one-time interview) and a time-ordered behavioral history $H_t=(e_1,\dots,e_t)$. Given stimulus $X$, the person emits a discrete response $Y\in\cY$ ($|\cY|=K\ge 2$). Entropies $\Ent$ and mutual informations $\MI$ are in nats; $\KL$, $\TV(P,Q)=\sup_A|P(A)-Q(A)|=\frac12\|P-Q\|_1$, and $\Wone$ denote Kullback--Leibler divergence, total variation, and Wasserstein-1 distance~\citep{villani2009}. All proofs appear in Appendix~\ref{app:proofs}.

\begin{definition}[Person representation and risk]
A person representation is a measurable map $S=\varphi(X,Z,H_t,\xi)$ with exogenous noise $\xi\perp (X,Y,Z,H_t)$, and a simulator is a Markov kernel $q(\cdot\mid x,s)$ on $\cY$. $S$ is \emph{descriptor-only} if $\varphi$ omits $H_t$, \emph{time-agnostic} if it depends only on the unordered multiset of event contents, and \emph{recursive} if $S_t=U(S_{t-1},e_t)$ from $S_0(Z)$. Conditioned on a fitted simulator independent of the evaluated person, its risk is $L(q;S)=\E[-\log q(Y\mid X,S)]$.
\end{definition}

\begin{lemma}[Risk decomposition]
\label{lem:decomp}
For every representation $S$ and simulator $q$,
\begin{equation}
L(q;S)=\underbrace{\Ent(Y\mid X,Z,H_t)}_{\text{irreducible noise}}
+\underbrace{\MI(Y;Z,H_t\mid X,S)}_{\text{representation gap}}
+\underbrace{\E\big[\KL\big(P_{Y\mid X,S}\,\big\|\,q(\cdot\mid X,S)\big)\big]}_{\text{model error}}.
\label{eq:decomp}
\end{equation}
\end{lemma}

For a fixed representation $S$, scaling model parameters, refining prompts, or fine-tuning on larger corpora can reduce only \emph{model error}. The \emph{representation gap} is fixed entirely by what $S$ retains about the person. Four consequences follow immediately.

\subsection{The Descriptor Gap and Behavioral Blind Spot}

\begin{theorem}[Descriptor gap and error floor]
\label{thm:gap}
For every descriptor-only representation $S$ and every simulator $q$,
\begin{equation}
L(q;S)\;\ge\;\Ent(Y\mid X,Z)\;=\;\Ent(Y\mid X,Z,H_t)+\Delta_{\mathrm{desc}},
\qquad \Delta_{\mathrm{desc}}:=\MI(Y;H_t\mid X,Z).
\end{equation}
Hence, for any measurable point predictor $\hat y(X,S)\in\cY$, Fano's inequality yields $\Prob(\hat y\ne Y)\ge\Phi_K^{-1}(\Ent(Y\mid X,Z,H_t)+\Delta_{\mathrm{desc}})$, where $\Phi_K(p)=h_b(p)+p\log(K-1)$ with binary entropy $h_b(p)=-p\log p-(1-p)\log(1-p)$ (in nats) on $[0,1-1/K]$. In addition, drawing $N$ synthetic profiles or outputs $O=(Z_1,\dots,Z_N)$ in a standard Borel space such that the joint collection $(O,\xi)$ is conditionally independent of $(Y,H_t)$ given $(X,Z)$ (as in silicon sampling or synthetic populations) leaves any aggregate $W=g(X,Z,O)$ descriptor-only and cannot reduce $\Delta_{\mathrm{desc}}$ for any $N$.
\end{theorem}

Persona prompting, silicon sampling, synthetic demographic populations, static interview twins, and fine-tuned models receiving static profiles at inference are all descriptor-only. Because $\Delta_{\mathrm{desc}}$ depends only on the population and descriptor, no frontier model and no volume of sampling can close it. Worse, descriptor-only systems are blind to segments defined by past actions.

\begin{proposition}[Behavioral blind spot]
\label{prop:blind}
Let $G_1,G_2$ be measurable behavioral segments $\{H_t\in G_k\}$. For any stimulus $x$ at which both conditional descriptor laws $P_{Z\mid G_k,X=x}$ are defined, let $Q_{G_k}(\cdot\mid x)=\E[q(\cdot\mid x,S)\mid H_t\in G_k,X=x]$ be the simulated segment response of a descriptor-only simulator. Then
\begin{equation}
\TV\big(Q_{G_1}(\cdot\mid x),Q_{G_2}(\cdot\mid x)\big)\;\le\;\TV\big(P_{Z\mid G_1,X=x},P_{Z\mid G_2,X=x}\big).
\end{equation}
If two behavioral segments share the same conditional descriptor distribution, the simulated difference between them is identically zero regardless of their true behavioral divergence.
\end{proposition}

\subsection{Modal Aggregation Imposes a Fidelity Floor}

When simulators aggregate multiple independent model draws by plurality voting to boost accuracy, they collapse distributional spread. Let $P$ be the true human distribution on an ordered scale $\cY\subset\R$ with diameter $D=\max\cY-\min\cY$ and minimum mean absolute deviation about a median $\MAD(P)=\min_m\E_P|Y-m|$.

\begin{theorem}[Fidelity floor of modal aggregation]
\label{thm:modal}
The following hold.
\begin{enumerate}[leftmargin=1.6em,topsep=1pt,itemsep=1pt,label=(\roman*)]
  \item Every point mass satisfies $\Wone(\delta_m,P)=\E_P|Y-m|\ge\MAD(P)$.
  \item Let $q$ have a unique mode $m_q$ with margin $\gamma=q(m_q)-\max_{y\ne m_q}q(y)>0$, and let $\hat Y_k$ be the plurality vote of $k$ independent draws from $q$ (with any fixed tie-breaker). Then $\Prob(\hat Y_k\ne m_q)\le(K-1)\,e^{-k\gamma^2/2}$ and
  \begin{equation}
  \Wone\big(\mathrm{Law}(\hat Y_k),P\big)\;\ge\;\E_P|Y-m_q|-D\,(K-1)\,e^{-k\gamma^2/2}
  \;\xrightarrow{k\to\infty}\;\E_P|Y-m_q|\ge\MAD(P).
  \end{equation}
\end{enumerate}
\end{theorem}

\begin{figure}[tp]
\centering
\includegraphics[width=0.88\linewidth]{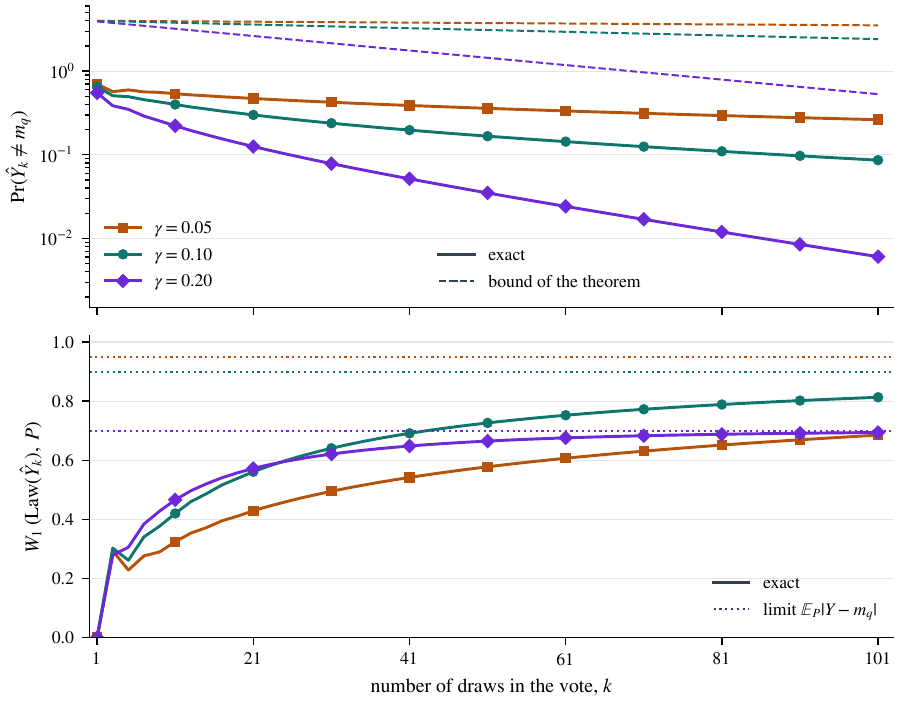}
\caption{Plurality voting collapse (Theorem~\ref{thm:modal}) on a five-point scale ($P=q$, three margins $\gamma$). \textbf{Top:} Exact probability of missing the mode alongside the exponential theorem bound. \textbf{Bottom:} Resulting $\Wone$ distance driving the distribution toward a point mass at distance $\E_P|Y-m_q|$.}
\label{fig:modal}
\end{figure}

Figure~\ref{fig:modal} illustrates this collapse on a five-point scale: even when $q=P$ exactly, voting across draws drives Wasserstein distance away from zero and exponentially toward the dispersion floor.

\subsection{Time-Agnostic Pooling and Snapshots Degrade Under Drift}
\label{sec:driftsec}

To isolate the cost of ignoring timestamps, as in PPlug~\eqref{eq:pplug} or static interviews, consider a drifting real-valued preference observed through noise:
\begin{equation}
\theta_{t}=\theta_{t-1}+w_t,\qquad y_t=\theta_t+v_t,\qquad w_t\sim\mathcal N(0,\sw),\quad v_t\sim\mathcal N(0,\sv),\qquad \sw,\sv>0,
\label{eq:ssm}
\end{equation}
with mutually independent noise terms (independent of $\theta_0$) and drift-to-noise ratio $\rho=\sw/\sv$. By convexity, any linear time-agnostic pool whose weights are exchangeable across positions, sum to one, and are independent of the noise has mean-square error at least that of the uniform pool $\bar y_n=\frac1n\sum_{j=0}^{n-1}y_{t-j}$. Part~(iv) and Corollary~\ref{cor:attn} below extend the drift lower bound beyond linear pools to arbitrary nonlinear and data-dependent time-agnostic estimators, including content-only attention.

\begin{theorem}[Drift penalty]
\label{thm:drift}
Under~\eqref{eq:ssm}, measuring one-step prediction error $\MSE=\E(\theta_{t+1}-\hat\theta_{t+1\mid t})^2$:
\begin{enumerate}[leftmargin=1.6em,topsep=1pt,itemsep=1pt,label=(\roman*)]
  \item For $t\ge n$, the uniform pool has $\MSE_{\mathrm{pool}}(n)=\sw\big(\tfrac12+\tfrac n3+\tfrac1{6n}\big)+\sv/n$, which diverges linearly at rate $\sw/3$ per event.
  \item The stationary Kalman recursion $\mu_t=\mu_{t-1}+\kappa(y_t-\mu_{t-1})$ with gain $\kappa=\tfrac12(\sqrt{\rho^2+4\rho}-\rho)$ attains stationary error $\MSE_{\mathrm{rec}}=\tfrac{\sw}{2}\big(1+\sqrt{1+4/\rho}\big)$ at constant memory and $O(1)$ update cost per event, and no fixed-weight linear predictor whose weights sum to one achieves lower error at any $t\ge 1$.
  \item Even with the window length $n$ tuned optimally, $\lim_{\rho\to 0}\big(\min_{n\ge 1}\MSE_{\mathrm{pool}}(n)\big)/\MSE_{\mathrm{rec}}=2/\sqrt{3}\approx 1.155$ (finite-$\rho$ ratios: $1.08$ at $\rho=1$, $1.13$ at $\rho=0.1$, $1.147$ at $\rho=0.01$).
  \item For $t\ge n$, every measurable estimator $\hat\theta=f(y_{t-n+1},\dots,y_t)$ that is time-reversal invariant ($f(y_t,\dots,y_{t-n+1})=f(y_{t-n+1},\dots,y_t)$) and shift-equivariant ($f(y+c\mathbf 1)=f(y)+c$ for all $c\in\R$), including permutation-invariant pools and nonlinear data-dependent softmax attention, satisfies $\E(\theta_{t+1}-\hat\theta)^2\ge\tfrac{n+3}{4}\sw$, diverging linearly at rate at least $\sw/4$ per event.
\end{enumerate}
\end{theorem}

\begin{corollary}[Snapshot staleness]
\label{cor:stale}
Under~\eqref{eq:ssm}, any estimate $\hat\theta$ formed at time $t_0$ with finite error $\epsilon_0^2=\E(\theta_{t_0}-\hat\theta)^2$, used unchanged after $\tau\in\mathbb Z_{\ge 0}$ discrete drift steps with $(w_{t_0+1},\dots,w_{t_0+\tau})$ jointly independent of $(\theta_{t_0},\hat\theta)$, incurs error $\E(\theta_{t_0+\tau}-\hat\theta)^2=\epsilon_0^2+\tau\sw$.
\end{corollary}

\begin{corollary}[Content-only attention under stationary drift]
\label{cor:attn}
Suppose preferences follow the stationary Gaussian AR(1) process $\theta_t=\phi\theta_{t-1}+w_t$ ($0<\phi<1$, $\theta_1\sim\mathcal N(0,\sigma_\theta^2)$ with $\sigma_\theta^2=\sw/(1-\phi^2)$) observed as $y_t=\theta_t+v_t$. For any stimulus $x$ independent of $(y,\theta)$ and any measurable time-reversal-invariant estimator $\hat\theta=f(x,y_1,\dots,y_n)$ (requiring neither linearity nor shift-equivariance, and covering arbitrary query-key content-only attention),
\begin{equation}
\E\big[(\theta_{n+1}-\hat\theta)^2\big]\;\ge\;\sw+\frac{\phi^2(1-\phi^{n-1})}{2(1-\phi^2)}\,\sw,
\label{eq:ar1bound}
\end{equation}
which approaches $\tfrac{n+3}{4}\sw$ as $\phi\to 1^-$ (and $\sw+\tfrac{\phi^2}{2(1-\phi^2)}\sw$ as $n\to\infty$), whereas the stationary Kalman filter maintains error at most $\MSE_{\mathrm{rec}}$ independently of $n$.
\end{corollary}

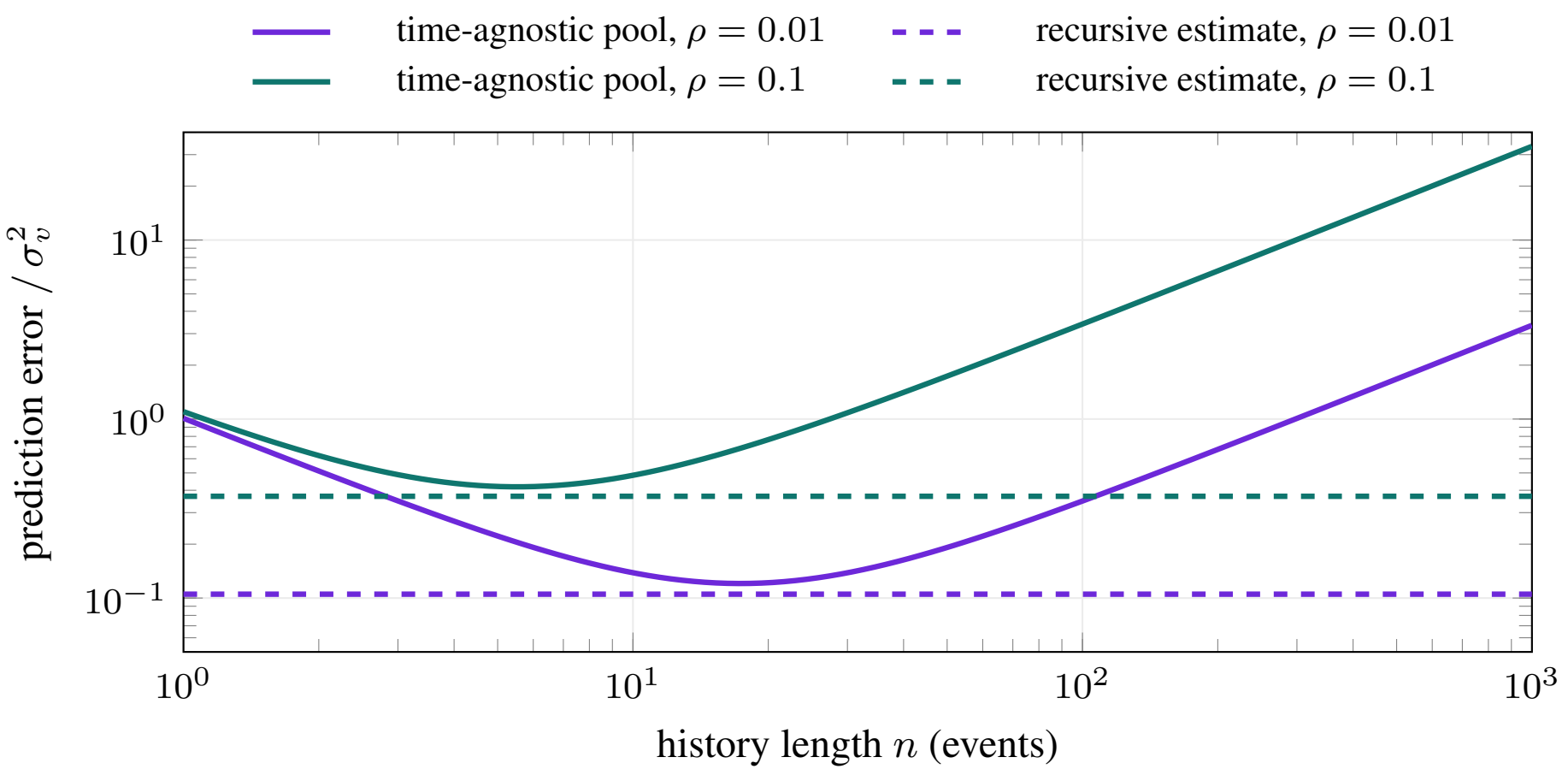
\begin{figure}[t]
\centering
\begin{tikzpicture}
\begin{axis}[
  width=0.86\linewidth,height=5.6cm,
  xmode=log,ymode=log,
  xlabel={history length $n$ (events)},
  ylabel={prediction error $/\,\sv$},
  xmin=1,xmax=1000,ymin=0.05,ymax=40,
  legend columns=2,
  legend style={font=\footnotesize,at={(0.5,1.03)},anchor=south,draw=none,fill=none,column sep=12pt},
  legend cell align=left,
  tick label style={font=\footnotesize},label style={font=\small},
  grid=major,grid style={gray!15},
  domain=1:1000,samples=120]
\addplot[tlpurple,very thick] {0.01*(0.5+x/3+1/(6*x))+1/x};
\addlegendentry{time-agnostic pool, $\rho=0.01$}
\addplot[tlpurple,very thick,dashed] {0.1051+0*x};
\addlegendentry{recursive estimate, $\rho=0.01$}
\addplot[tlteal,very thick] {0.1*(0.5+x/3+1/(6*x))+1/x};
\addlegendentry{time-agnostic pool, $\rho=0.1$}
\addplot[tlteal,very thick,dashed] {0.3702+0*x};
\addlegendentry{recursive estimate, $\rho=0.1$}
\end{axis}
\end{tikzpicture}
\caption{Drift penalty (Theorem~\ref{thm:drift}): prediction error of a time-agnostic pool over $n$ events (solid) versus the stationary recursive filter (dashed) at two drift-to-noise ratios $\rho=\sw/\sv$. Beyond an optimal window, adding more unordered history degrades the pool linearly.}
\label{fig:drift}
\end{figure}

A two-hour interview can shrink $\epsilon_0^2$, but without updates the linear staleness penalty $\tau\sw$ accumulates steadily with elapsed time (Figure~\ref{fig:drift}).

\subsection{Sufficiency of a Recursive Posterior and Benchmark Saturation}

\begin{assumption}[Latent-variable behavior]
\label{ass:hmm}
Given $Z$, for every $t\ge 1$, the person's latent preference $\theta_t$ in a standard Borel space $\Theta$, stimuli $x_s$, and responses $y_s$ satisfy the Markov factorization
\[
\pi_Z(d\theta_0)\prod_{s=1}^t T(d\theta_s\mid\theta_{s-1})\,\mu_s(dx_s\mid Z,H_{s-1})\,p(y_s\mid x_s,\theta_s)
\]
with $e_s=(x_s,y_s)$.
\end{assumption}

\begin{theorem}[Sufficiency of the recursive posterior]
\label{thm:belief}
Under Assumption~\ref{ass:hmm}, the posterior $b_t=\Prob(\theta_t\in\cdot\mid Z,H_t)$ satisfies $b_t=U(b_{t-1},e_t)$ almost surely for a fixed update map $U$ independent of $H_{t-1}$, and achieves zero representation gap: $\MI(Y_{t+1};Z,H_t\mid X_{t+1},b_t)=0$.
\end{theorem}

Theorem~\ref{thm:belief} adapts classical filtering~\citep{kalman1960,astrom1965} into a simulator design principle: under Assumption~\ref{ass:hmm}, an exact recursive posterior closes the representation gap while replacing $O(t)$ per-request re-encoding of raw history with an $O(1)$ update. Recomputing an equally informative summary from full history on every call preserves statistical accuracy; recursive updates supply constant-time scaling and unbounded horizon without fixed-window truncation. The next proposition connects this posterior directly to the finite-dimensional exponential recursion~\eqref{eq:vector}--\eqref{eq:mread}.

\begin{proposition}[Finite-dimensional sufficiency and multi-scale hedging]
\label{prop:multiscale}
The following hold for the exponential recursion~\eqref{eq:vector}.
\begin{enumerate}[leftmargin=1.6em,topsep=1pt,itemsep=1pt,label=(\roman*)]
  \item Under linear-Gaussian drift~\eqref{eq:ssm} with regular spacing $\delta>0$, the stationary posterior $b_t$ of Theorem~\ref{thm:belief} is Gaussian with deterministic variance and mean equal to the single-scale decayed average $A_j(t)/c_j(t)$ at $\tau_j=-\delta/\log(1-\kappa)$. More generally, for natural exponential-family likelihoods $p(y_s\mid\theta)=h(y_s)\exp(\eta(\theta)^\top v_s - A(\eta(\theta)))$ under geometric likelihood discounting with factor $\lambda_j=e^{-(t_s-t_{s-1})/\tau_j}$, the posterior remains in the conjugate family with exact natural parameters $(A_j(t),c_j(t))$ updated by~\eqref{eq:vector}.
  \item Under~\eqref{eq:ssm} with unknown drift-to-noise ratio $\rho>0$ and optimal gain $\kappa^\star=\tfrac12(\sqrt{\rho^2+4\rho}-\rho)$, any exponential smoother at gain $\kappa\in(0,1]$ achieves stationary error
  \begin{equation}
  \frac{\MSE(\kappa)}{\MSE(\kappa^\star)}\;=\;1+\frac{(\kappa-\kappa^\star)^2}{\kappa\,\kappa^\star\,(2-\kappa)}.
  \label{eq:gainratio}
  \end{equation}
  Hence a geometric bank of $J$ scales whose gains $\kappa_1<\dots<\kappa_J$ satisfy $\kappa_{j+1}/\kappa_j\le r$ guarantees that for every $\rho$ with $\kappa^\star\in[\kappa_1,\kappa_J]$,
  \begin{equation}
  \min_{1\le j\le J}\frac{\MSE(\kappa_j)}{\MSE(\kappa^\star)}\;\le\;\sqrt{r}+\frac{1}{\sqrt{r}}-1.
  \label{eq:multiscale}
  \end{equation}
\end{enumerate}
\end{proposition}

By contrast, compressing people into $M$ discrete archetypes caps mutual information at $\log M$, and benchmarks where $S$ carries little signal cannot distinguish methods:

\begin{proposition}[Benchmark saturation]
\label{prop:saturation}
Let $A(S)=\E[\max_y P(y\mid X,S)]$ and $A_0=\E[\max_y P(y\mid X)]$. Then $A(S)-A_0\le\sqrt{\tfrac12\,\MI(Y;S\mid X)}$. The same bound governs the optimal expected utility gap $\E[\sup_a\E[u(a,Y)\mid X,S]]-\E[\sup_a\E[u(a,Y)\mid X]]$ for any bounded utility $u(a,y)\in[0,1]$.
\end{proposition}

\section{Empirical Evaluation}
\label{sec:experiments}

Our empirical study follows a single logical chain across four benchmarks:
(1) holding static descriptions fixed on social-science studies produces a narrow plateau across 72 simulator configurations;
(2) moving to three real-world business logs reveals that time-ordered behavior carries six to nine times the signal of static profiles on the two retail logs (and positive gain where static descriptions are slightly negative on short video), while unupdated snapshots decay within weeks;
(3) head-to-head evaluation shows PPlug-BV$^{+}$ and plain PPlug-BV outperforming frozen, persona, PPlug, and in-context simulators on both held-out log-loss and \emph{who responds} (overall and strictly within each stimulus); and
(4) direct evaluation of five December 2026 frontier models and three 24B--35B open models confirms that model scale alone does not close the behavioral representation gap.

\subsection{The Descriptor-Only Plateau}
\label{sec:plateau-summary}

On the 226-example held-out split (20 test studies) of a 210-study social-science corpus~\citep{kolluri2025,das2026posterior}, where every prompt provides only a static respondent description and no behavioral history, we scored 72 simulator configurations under one pipeline (frontier zero-shot models, sampled personas, LoRA fine-tunes, multi-teacher distillations, and 4- to 7-way ensembles) alongside a separate silicon-sampling run ($N=20$; representative table and plot in Appendix~\ref{app:plateau}).

All 72 systems cluster inside a band of $0.083$ in scaled modal accuracy\footnote{Defined on each item's ordered scale $[s_{\min},s_{\max}]$ as $1-|\hat s - s^\star|/(s_{\max}-s_{\min})$ following~\citet{das2026posterior}, distinct from exact binary classification accuracy.} ($0.688$ to $0.771$, median pairwise gap $0.020$), and six systems scored on a separate untouched 20-study split remain inside the same band. Consistent with Theorem~\ref{thm:gap}, silicon sampling is the weakest LLM configuration in modal accuracy ($0.571$, below both a single zero-shot call and the uniform-random reference at $0.608$, though with far lower $\Wone=5.21$ than uniform random's $67.17$, and above the demographic-mean reference at $0.479$). Consistent with Theorem~\ref{thm:modal}, no ensemble beats its strongest member ($0.770$), while ensemble Wasserstein distance worsens from $2.85$ (4-way) to $4.12$ (7-way). On distributional fidelity ($\Wone$), our prior TL-Twin operating-point family from~\citet{das2026posterior} achieves the lowest overall $\Wone$ on this benchmark: every TL-Twin model beats every compared frontier LLM in $\Wone$ (TL-Twin Alpha at $\Wone=\mathbf{1.16}$, Beta at $2.20$, Gamma at $2.28$, and Delta at $2.36$, versus $2.59$--$4.19$ for zero-shot frontier models and $2.47$--$2.61$ for sampled-persona frontier models), while TL-Twin Delta ($0.750$) and Gamma ($0.749$) match frontier modal accuracy. Because any static-profile benchmark omits individual behavioral history, Theorem~\ref{thm:gap} lower-bounds descriptor-only expected log-loss by $\Ent(Y\mid X,Z)$ even for an optimally specified simulator. Separate checks on two survey corpora (Twin-2K-500 and the full social-science corpus) confirm that fitted models on static demographics and earlier survey answers yield gains of at most $0.009$ nats (and $-0.108$ nats for demographics alone; Appendix~\ref{app:plateau}), compatible with the saturation regime of Proposition~\ref{prop:saturation}. Evaluating whether a simulator truly models \emph{who} responds therefore requires real business stimuli paired with recorded behavioral histories.

\subsection{Three Real-World Behavioral Domains and Protocol}
\label{sec:setup}

We evaluate across three public behavioral logs spanning marketing offers, randomized messaging, and content engagement:
\begin{itemize}[leftmargin=1.4em,topsep=2pt,itemsep=2pt]
  \item \textbf{The Complete Journey~\citep{dunnhumby_complete_journey}:} 24 retail coupon campaigns from the one-year Complete Journey package release with prior basket histories, mailed to 1{,}546 grocery households (6{,}442 household-campaign pairs, $12.1\%$ overall redemption; $12.8\%$ across the primary splits) with 135{,}725 prior baskets (35 numeric basket features, 6 demographic fields with missing demographic records encoded explicitly).
  \item \textbf{X5 RetailHero~\citep{x5retailhero2019}:} A randomized SMS campaign on 200{,}039 loyalty customers (99{,}981 treated, $63.65\%$ purchase vs.\ $60.33\%$ control; $62.0\%$ overall) with 4.0 million prior receipts (51 receipt features, 4 profile fields).
  \item \textbf{KuaiRand-Pure~\citep{gao2022kuairand}:} 1{,}186{,}059 random short-video exposures across 7{,}583 videos ($17.6\%$ click rate; $17.8\%$ across splits) paired with 1.44 million feed-history events (category, length, play ratio, click, like, hour, and translated captions); each split samples 2{,}000 users ($\approx 17{,}800$ test rows). We evaluate both \emph{seen} and \emph{unseen} (held-out) videos.
\end{itemize}

\paragraph{Protocol and statistical testing.}
Every dataset uses five random person-level splits ($60/20/20$ train, validation, and test): within each split, training, validation, and test people are strictly disjoint (while people may recur across different splits), and every history event strictly precedes the stimulus. All models are evaluated on identical held-out rows by log-loss in nats relative to a frozen training-only stimulus base rate. To gauge mutual information beyond base-rate calibration, we also report the empirical estimate of the variational information bound~\citep{poole2019variational}
\begin{equation}
\E\big[\log q(Y\mid X,S)-\log r(Y\mid X)\big]\;\le\;\MI(Y;S\mid X),
\label{eq:infobound}
\end{equation}
where in population $r(y\mid x)=\E[q(y\mid X,S)\mid X=x]$ (for $q>0$), estimated empirically by averaging $q$ over test people shown stimulus $x$. For every pairwise comparison within a split, we compute a 95\% person-level bootstrap confidence interval ($B=1{,}000$) on the log-loss difference; two models are \emph{separated} on a split when this interval excludes zero, and have \emph{similar observed mean loss} when separated on at most one of five splits.

Trained language-model simulators share a frozen Flan-T5 base backbone~\citep{chung2022flan} with trained soft instruction tokens and a calibrated residual output (better of 2 trainings on validation loss; 1 on X5). Non-LM controls use the same histogram gradient-boosted tree learner~\citep{ke2017lightgbm} (plus a 64-unit GRU sequence baseline~\citep{cho2014gru}) so differences isolate the person representation.

\subsection{Where Individual Signal Lives: Behavior, Timing, and Staleness}
\label{sec:info}

\begin{figure}[tp]
\centering
\includegraphics[width=0.90\linewidth]{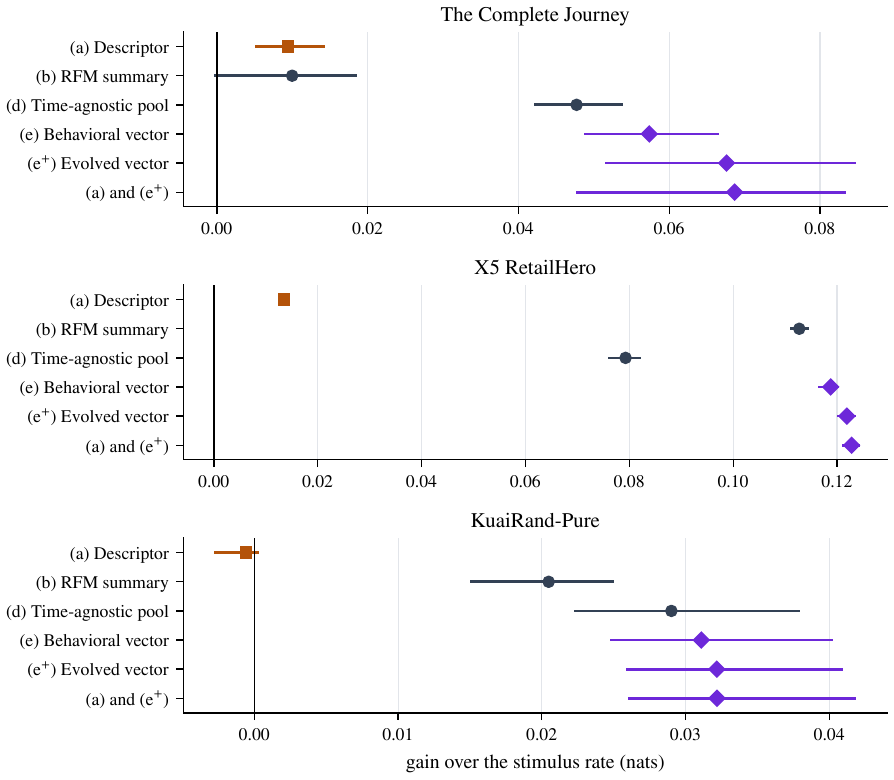}
\caption{Held-out log-loss gain over the stimulus rate across person representations on all three domains (five fresh splits; mean and min--max range, same tree learner). Time-ordered behavioral vectors carry six to nine times the gain of static descriptors on retail logs.}
\label{fig:information}
\end{figure}

\begin{figure}[tp]
\centering
\includegraphics[width=0.88\linewidth]{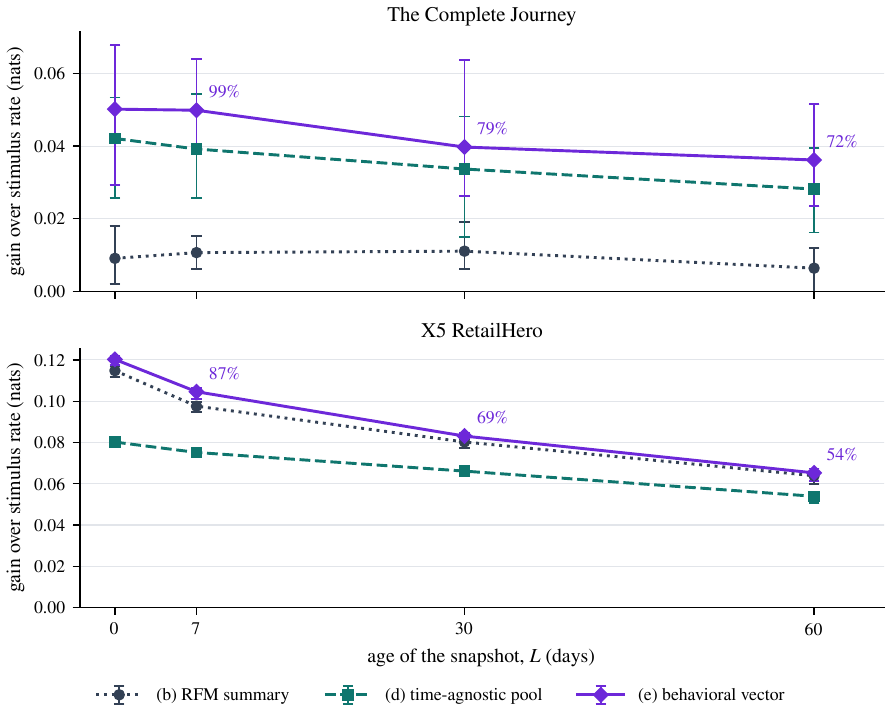}
\caption{Staleness decay when the behavioral vector is frozen $L$ days before the stimulus (Corollary~\ref{cor:stale}). Within 30 days, an unupdated snapshot loses $21\%$ (coupons) to $31\%$ (messages) of its predictive gain.}
\label{fig:stale}
\end{figure}

Holding the tree learner fixed isolates how much predictive signal each representation carries: Table~\ref{tab:info} and Figure~\ref{fig:stale} report five representation-gain splits on the two retail logs, while Figure~\ref{fig:information} shows the representation ladder across all three domains on the five separate fresh splits used in Section~\ref{sec:head}.

\begin{table}[t]
\centering
\caption{\textbf{Left:} Gain in held-out log-loss (nats) over the stimulus rate and AUC across person representations read by the same tree learner (plus GRU), mean $\pm$ sd over five person splits. \textbf{Right:} Simulated vs.\ measured response gap between the most recent third and longest-lapsed third of customers (Proposition~\ref{prop:blind}).}
\label{tab:info}
\small
\setlength{\tabcolsep}{4pt}
\resizebox{\linewidth}{!}{%
\begin{tabular}{@{}lcccc|cc@{}}
\toprule
 & \multicolumn{2}{c}{Complete Journey} & \multicolumn{2}{c|}{X5 RetailHero} & \multicolumn{2}{c}{Segment gap (Recent $-$ Lapsed)} \\
Representation & Gain (nats) & AUC & Gain (nats) & AUC & Complete Journey & X5 RetailHero \\
\midrule
Measured segment gap & -- & -- & -- & -- & $0.049\pm 0.025$ & $0.382\pm 0.003$ \\
\midrule
(a) Static descriptor & $0.008\pm 0.004$ & $0.691$ & $0.014\pm 0.001$ & $0.597$ & $0.007\pm 0.004$ & $0.032\pm 0.001$ \\
(h) Persona prompt (LM) & -- & -- & -- & -- & $0.013\pm 0.004$ & $0.023\pm 0.002$ \\
(f) Eight $k$-means segments & $0.007\pm 0.001$ & $0.689$ & $0.013\pm 0.003$ & $0.590$ & $0.001\pm 0.005$ & $0.038\pm 0.012$ \\
(b) RFM summary & $0.009\pm 0.007$ & $0.698$ & $0.115\pm 0.002$ & $0.772$ & $0.040\pm 0.011$ & $0.376\pm 0.001$ \\
(d) Time-agnostic pool & $0.042\pm 0.010$ & $0.781$ & $0.080\pm 0.002$ & $0.731$ & $0.007\pm 0.012$ & $0.197\pm 0.003$ \\
\quad (d) + timing part of (e) & $0.048\pm 0.010$ & $0.792$ & $0.120\pm 0.002$ & $0.778$ & -- & -- \\
\quad decayed means of (e) alone & $0.049\pm 0.013$ & $0.794$ & $0.090\pm 0.001$ & $0.743$ & -- & -- \\
(e) Behavioral vector & $0.050\pm 0.014$ & $0.797$ & $0.120\pm 0.002$ & $0.778$ & $0.040\pm 0.011$ & $0.375\pm 0.003$ \\
(a) + (e) Descriptor + vector & $0.052\pm 0.015$ & $0.802$ & $0.122\pm 0.002$ & $0.780$ & -- & -- \\
Trained sequence model (GRU) & $0.051\pm 0.011$ & $0.799$ & $0.117\pm 0.002$ & $0.775$ & $0.047\pm 0.013$ & $0.372\pm 0.008$ \\
(k) PPlug-BV & -- & -- & -- & -- & $0.045\pm 0.008$ & $0.376\pm 0.004$ \\
\bottomrule
\end{tabular}}
\end{table}

On its own, the behavioral vector (e) carries six to nine times the predictive signal of static descriptions on the two retail logs: $0.050$ vs.\ $0.008$ nats on The Complete Journey ($6.3\times$) and $0.120$ vs.\ $0.014$ nats on X5 ($8.6\times$), separated on all 10 splits. Adding the behavioral vector to the descriptor cuts held-out log-loss by $0.044\pm 0.013$ and $0.107\pm 0.001$ nats (incremental fitted-model gains over static descriptors, computed from unrounded per-split losses), whereas adding demographics to the behavioral vector yields only $0.002$ nats on these splits ($0.004$ nats on the fresh coupon splits of Table~\ref{tab:final}). The empirical estimate of the variational information functional~\eqref{eq:infobound} was positive on every split, with minimum observed values of $0.009$ nats on coupons and $0.114$ on X5. Compressing the vector into eight unsupervised $k$-means persona segments loses $86\%$--$89\%$ of the gain ($0.007$ and $0.013$ nats).

The behavioral blind spot of Proposition~\ref{prop:blind} appears directly in segment splits. Partitioning customers into recent versus lapsed thirds produces a measured response gap of $0.382$ on X5 ($0.049$ on coupons). Static descriptors and persona prompts report gaps of only $0.032$ and $0.023$ ($<10\%$ of reality), and time-agnostic pooling recovers only half ($0.197$). The behavioral vector ($0.375$) and PPlug-BV ($0.376$) track reality within one point.

Timing and freshness also account for a large share of the gain. Knowing \emph{when} events happened adds $0.040$ nats over time-agnostic pooling on X5 (separated on 5/5 splits; adding the timing features to the time-agnostic pool recovers all $0.040$) and $0.008$ nats on coupons (where adding timing features recovers $0.006$ and decayed means recover $0.007$). Freezing the behavioral vector $L$ days prior to the stimulus causes rapid staleness (Figure~\ref{fig:stale}): after 30 days it loses $21\%$ (coupons) and $31\%$ (X5) of its gain, and after 60 days $28\%$ and $46\%$, matching Corollary~\ref{cor:stale}.

\subsection{Head-to-Head Across Simulation Paradigms}
\label{sec:head}

\begin{figure}[tp]
\centering
\includegraphics[width=0.90\linewidth]{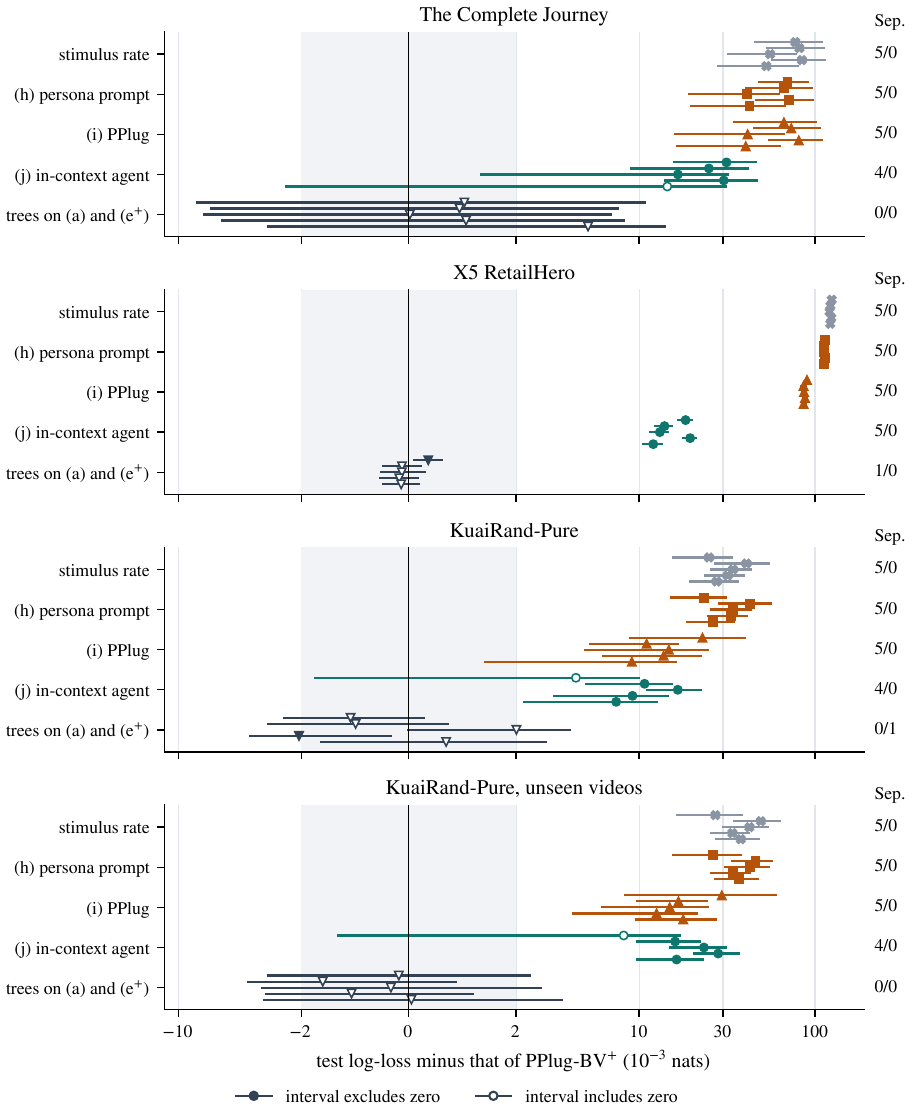}
\caption{Per-split paired log-loss margins ($\Delta = \text{model} - \text{PPlug-BV}^{+}$) with 95\% person-bootstrap intervals across all five fresh splits (top to bottom by seed). Filled markers indicate statistically separated splits. The horizontal axis is linear inside $[-0.002, +0.002]$ (shaded) and logarithmic outside.}
\label{fig:forest}
\end{figure}

We now compare PPlug-BV and PPlug-BV$^{+}$ head-to-head against frozen LMs, persona prompting, PPlug (with input encoder both frozen and trained), in-context history agents, classical feature sets, and sequence models across all three domains on five fresh splits (Table~\ref{tab:final} and Figure~\ref{fig:forest}).

\begin{table}[t]
\centering
\caption{Head-to-head held-out log-loss (nats, mean over five fresh person splits) across all three domains. $\Delta$ is model loss minus PPlug-BV$^{+}$ loss (positive favors PPlug-BV$^{+}$; computed from unrounded per-split losses, so displayed subtractions may differ by $0.0001$). Sep.\ counts splits where the 95\% person-bootstrap interval excludes zero (PPlug-BV$^{+}$ ahead / behind). Stimulus-rate base losses: $0.3720$ (coupons), $0.6633$ (X5), $0.4468$ (KuaiRand-Pure). Language-model rows: better of 2 trainings on validation loss (1 on X5).}
\label{tab:final}
\small
\setlength{\tabcolsep}{3pt}
\resizebox{\linewidth}{!}{%
\begin{tabular}{@{}lccccccccc@{}}
\toprule
 & \multicolumn{3}{c}{The Complete Journey} & \multicolumn{3}{c}{X5 RetailHero} & \multicolumn{3}{c}{KuaiRand-Pure} \\
Model & Loss & $\Delta$ & Sep. & Loss & $\Delta$ & Sep. & Loss & $\Delta$ & Sep. \\
\midrule
\multicolumn{10}{@{}l}{\emph{Language-model simulators, residual on the stimulus rate}} \\
(g) Frozen LM & $0.3714$ & $+0.0698$ & 5/0 & $0.6633$ & $+0.1228$ & 5/0 & $0.4466$ & $+0.0317$ & 5/0 \\
(h) Persona prompt & $0.3599$ & $+0.0583$ & 5/0 & $0.6536$ & $+0.1131$ & 5/0 & $0.4468$ & $+0.0319$ & 5/0 \\
(i) PPlug & $0.3622$ & $+0.0605$ & 5/0 & $0.6279$ & $+0.0874$ & 5/0 & $0.4292$ & $+0.0143$ & 5/0 \\
(i) PPlug, input encoder trained & $0.3617$ & $+0.0600$ & 5/0 & $0.6266$ & $+0.0861$ & 5/0 & $0.4279$ & $+0.0130$ & 3/0 \\
(j) In-context agent & $0.3252$ & $+0.0235$ & 4/0 & $0.5559$ & $+0.0154$ & 5/0 & $0.4245$ & $+0.0097$ & 4/0 \\
PPlug-BV without its vector & $0.3546$ & $+0.0529$ & 5/0 & $0.6239$ & $+0.0834$ & 5/0 & $0.4283$ & $+0.0135$ & 4/0 \\
\midrule
\multicolumn{10}{@{}l}{\emph{No language model}} \\
(a) Descriptor & $0.3625$ & $+0.0609$ & 5/0 & $0.6498$ & $+0.1093$ & 5/0 & $0.4474$ & $+0.0325$ & 5/0 \\
(b) RFM summary & $0.3620$ & $+0.0603$ & 5/0 & $0.5506$ & $+0.0100$ & 5/0 & $0.4263$ & $+0.0114$ & 4/0 \\
(d) Time-agnostic pool & $0.3243$ & $+0.0226$ & 3/0 & $0.5840$ & $+0.0435$ & 5/0 & $0.4178$ & $+0.0029$ & 1/0 \\
(c) Classical & $0.3153$ & $+0.0136$ & 2/0 & $0.5464$ & $+0.0058$ & 5/0 & $0.4159$ & $+0.0010$ & 1/0 \\
Trained sequence model (GRU) & $0.3121$ & $+0.0105$ & 1/0 & $0.5475$ & $+0.0070$ & 5/0 & $0.4201$ & $+0.0053$ & 3/0 \\
(e) Behavioral vector & $0.3146$ & $+0.0130$ & 3/0 & $0.5445$ & $+0.0040$ & 5/0 & $0.4157$ & $+0.0008$ & 0/0 \\
(a) and (e) & $0.3106$ & $+0.0089$ & 2/0 & $0.5431$ & $+0.0026$ & 5/0 & $0.4153$ & $+0.0004$ & 0/0 \\
(e$^{+}$) Evolved vector & $0.3044$ & $+0.0027$ & 0/0 & $0.5414$ & $+0.0009$ & 4/0 & $0.4146$ & $-0.0003$ & 0/0 \\
(a) and (e$^{+}$) & $0.3033$ & $+0.0016$ & 0/0 & $0.5405$ & $0.0000$ & 1/0 & $0.4146$ & $-0.0003$ & 0/1 \\
(a), (e$^{+}$), and the read & $0.3040$ & $+0.0024$ & 0/0 & $0.5405$ & $-0.0001$ & 0/0 & $0.4148$ & $-0.0001$ & 0/0 \\
\midrule
\multicolumn{10}{@{}l}{\emph{PPlug with behavioral vectors}} \\
(k) PPlug-BV & $0.3103$ & $+0.0086$ & 2/0 & $0.5433$ & $+0.0028$ & 5/0 & $0.4158$ & $+0.0009$ & 0/0 \\
(k$^{+}$) PPlug-BV$^{+}$: PPlug with the evolved vector & $0.3017$ & & & $0.5405$ & & & $0.4149$ & & \\
 
\bottomrule
\end{tabular}}
\end{table}

Across all three real-world domains, PPlug-BV$^{+}$ achieves the lowest mean log-loss of every language-model simulator. It beats the frozen LM, persona prompt, and PPlug (frozen encoder) on \textbf{all 5 splits in every domain} (by $0.058$--$0.070$ nats on coupons, $0.087$--$0.123$ on X5, and $0.014$--$0.032$ on short video), and beats the trained in-context agent on 4/5 splits on coupons ($+0.0235$), 5/5 on X5 ($+0.0154$), and 4/5 on short video ($+0.0097$): \textbf{10 of 12 comparisons separated on all five splits}. Training PPlug's input encoder end-to-end changes its loss by only $0.0005$--$0.0013$ nats, leaving PPlug-BV$^{+}$ ahead (9/12 on all five splits). Evaluating the exact published PPlug architecture of~\citet{liu2024pplug} (separate frozen history encoder, trainable input encoder without extra query projection, and per-item projection applied before attention weighting, $\sum_j\alpha_j\,\mathrm{Proj}(E_{\mathrm{his}}(h_j))$) across all five Complete Journey splits yields $0.3632$ nats (AUC $0.689$), statistically indistinguishable from our pooled baselines ($+0.0010$ vs.\ frozen encoder and $+0.0015$ vs.\ trained encoder, 0/5 splits separated) and separated behind PPlug-BV$^{+}$ by $+0.0616$ nats on all 5 splits.

The advantage holds without campaign-specific prior-response records and on unseen stimuli. Plain PPlug-BV (row (k)), which uses only the 32-event behavioral vector~\eqref{eq:mread} and time-aware read~\eqref{eq:read} without additional campaign-specific prior-response summaries (on KuaiRand-Pure, standard feed history naturally records past clicks and plays), still beats all four language-model simulators on average in every domain, separating ahead of frozen LM, persona prompting, and PPlug on 5/5 retail splits and $\ge 4/5$ video splits. On \emph{unseen short videos} held out completely from training (five fresh splits, overall rate loss $0.4682$; Figure~\ref{fig:forest}, bottom panel), PPlug-BV$^{+}$ ($0.4301$) maintains its lead over persona prompting ($0.4674$, 5/5), PPlug ($0.4484$, 5/5), and the in-context agent ($0.4485$, 4/5).

Comparison with tabular models shows that the behavioral vector carries the gain while the reader remains modular. Gradient-boosted trees on the descriptor and evolved vector ($0.3033$, $0.5405$, $0.4146$) achieve similar observed mean loss to PPlug-BV$^{+}$ ($0.3017$, $0.5405$, $0.4149$) across all three domains (separated on at most one split) and on unseen videos ($0.4294$ vs.\ $0.4301$). Component ablations confirm that moving any language-model variant onto the behavioral-vector readout accounts for virtually the entire gain, while scaling Flan-T5 from base (250M) to large (780M) leaves the ordering unchanged. This directly supports the paper's main thesis: in PPlug's separation of person from reader, the \emph{behavioral representation} drives accuracy, allowing the reader to be chosen for the task (fast trees for fixed targets, or a frozen language model when natural-language interfaces are required).

\subsection{Matching the Average vs.\ Knowing Who Responds}
\label{sec:who}

\begin{figure}[tp]
\centering
\includegraphics[width=0.90\linewidth]{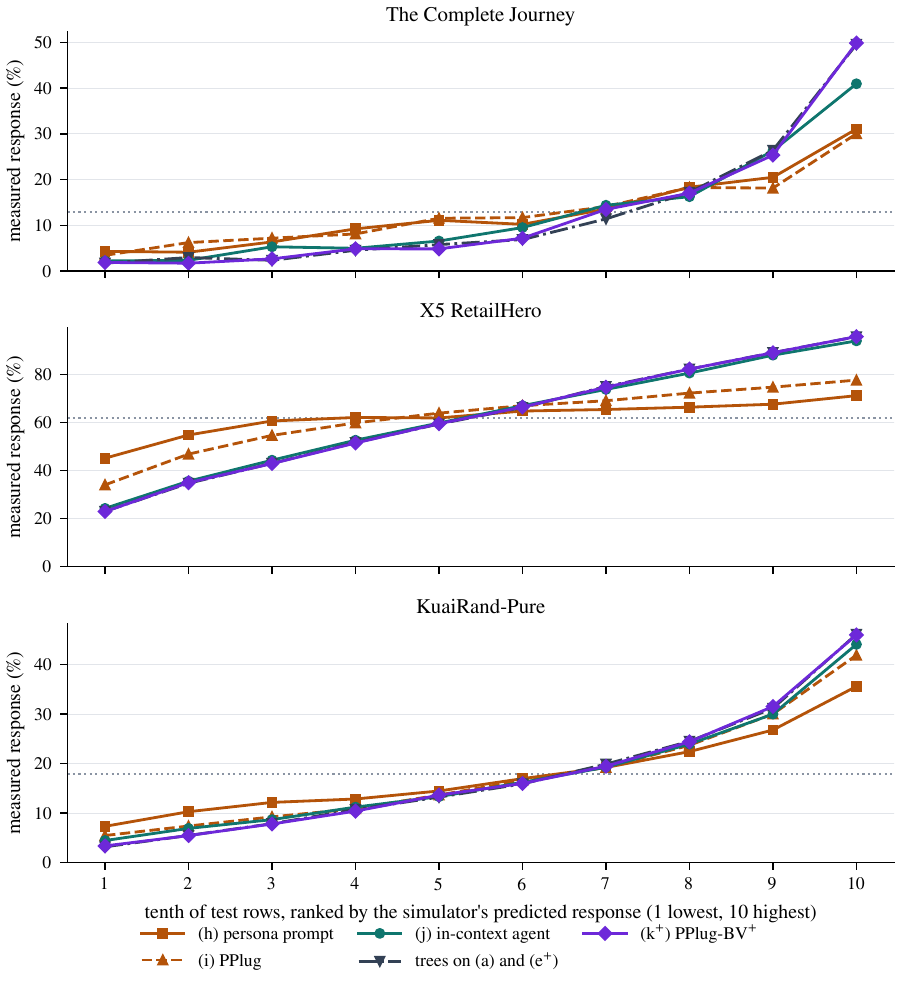}
\caption{Measured response rate across all ten predicted deciles (mean over five fresh splits). Dotted lines mark the overall base rate. Persona prompting and PPlug produce much flatter slopes across deciles than PPlug-BV$^{+}$ and trees on the same behavioral vector, which separate high- from low-propensity individuals.}
\label{fig:tenths}
\end{figure}

We next examine how individual-propensity ranking translates into targeting separation. Table~\ref{tab:who_combined} and Figure~\ref{fig:tenths} evaluate every simulator in Table~\ref{tab:final} on the operational propensity question: \emph{which tenth of test rows (household-campaign pairs, customers, or video exposures) are most likely to respond?}

\begin{table}[t]
\centering
\caption{Who responds across all three domains (mean over five fresh splits). Every evaluated simulator matches the overall response rate within 2 points (coupons), 0.5 points (X5), and 1 point (short video). Bot.\ and Top are the measured response rates (\%) in the lowest- and highest-ranked tenths of test rows; W-AUC is pair-weighted within-campaign AUC on coupons (grouped by campaign ID), within-arm AUC on X5 (treated vs.\ control), and within-video AUC on KuaiRand-Pure ($\sum_x n_x^+ n_x^- \mathrm{AUC}_x / \sum_x n_x^+ n_x^-$; stimulus popularity alone scores $0.500$; Frozen LM's $0.502$ on coupons reflects batch floating-point tie-breaking on identical prompts).}
\label{tab:who_combined}
\small
\setlength{\tabcolsep}{3.5pt}
\resizebox{\linewidth}{!}{%
\begin{tabular}{@{}lccccccccc@{}}
\toprule
 & \multicolumn{3}{c}{The Complete Journey} & \multicolumn{3}{c}{X5 RetailHero} & \multicolumn{3}{c}{KuaiRand-Pure} \\
Simulator & Bot.\ (\%) & Top (\%) & W-AUC & Bot.\ (\%) & Top (\%) & W-AUC & Bot.\ (\%) & Top (\%) & W-AUC \\
\midrule
Measured / rate baseline & \multicolumn{2}{c}{rate $12.8\%$} & $0.500$ & \multicolumn{2}{c}{rate $62.0\%$} & $0.500$ & \multicolumn{2}{c}{rate $17.8\%$} & $0.500$ \\
\midrule
(g) Frozen LM & $3.5$ & $18.8$ & $0.502$ & $60.4$ & $63.7$ & $0.500$ & $7.5$ & $35.6$ & $0.500$ \\
(h) Persona prompt & $4.3$ & $31.1$ & $0.654$ & $45.2$ & $71.2$ & $0.577$ & $7.3$ & $35.6$ & $0.519$ \\
(i) PPlug & $3.4$ & $30.0$ & $0.610$ & $34.1$ & $77.7$ & $0.651$ & $5.5$ & $41.9$ & $0.651$ \\
(j) In-context agent & $2.2$ & $40.9$ & $0.756$ & $24.3$ & $94.0$ & $0.767$ & $4.5$ & $44.1$ & $0.665$ \\
\midrule
(a) Descriptor, trees & $4.2$ & $29.2$ & $0.628$ & $44.0$ & $74.2$ & $0.592$ & $7.8$ & $35.9$ & $0.542$ \\
(a) and (e$^{+}$), trees & $1.7$ & $49.6$ & $0.813$ & $23.1$ & $95.8$ & $0.780$ & $3.2$ & $46.1$ & $0.692$ \\
(k$^{+}$) PPlug-BV$^{+}$ & $1.9$ & $49.9$ & $0.813$ & $23.0$ & $95.8$ & $0.780$ & $3.4$ & $46.0$ & $0.695$ \\
 
\bottomrule
\end{tabular}}
\end{table}

Every simulator in Table~\ref{tab:who_combined} is well calibrated (expected calibration error $\le 0.027$) and reproduces the population average within two percentage points, yet their targeting accuracy differs widely. On coupon campaigns (base rate $12.8\%$), the top tenth ranked by PPlug-BV$^{+}$ redeems at \textbf{$49.9\%$}, compared to \textbf{$31.1\%$} for persona prompting ($+18.8$ points), \textbf{$30.0\%$} for PPlug ($+19.9$ points), and \textbf{$40.9\%$} for the in-context agent. On X5 (base rate $62.0\%$), PPlug-BV$^{+}$ separates \textbf{$95.8\%$} (top tenth) from \textbf{$23.0\%$} (bottom tenth), a $72.8$-point spread, whereas persona prompting manages only $71.2\%$ vs.\ $45.2\%$ ($26.0$-point spread).

Because some videos or campaigns are inherently more popular, overall ranking mixes stimulus popularity with person modeling. Scoring pairs strictly \emph{within each campaign, treatment arm, or video}\footnote{Pair-weighted across stimuli as $\sum_x n_x^+ n_x^- \mathrm{AUC}_x / \sum_x n_x^+ n_x^-$, where stimulus-rate models score $0.500$. On The Complete Journey, Type A campaigns personalize coupon subsets per household, so grouping by campaign ID measures within-campaign discrimination; Frozen LM's $0.502$ vs.\ $0.500$ reflects GPU batch floating-point tie-breaking on identical prompts.} removes popularity confounds and isolates individual fidelity: PPlug-BV$^{+}$ reaches $\mathbf{0.813}$, $\mathbf{0.780}$, and $\mathbf{0.695}$ across the three logs, against $\mathbf{0.654}$, $\mathbf{0.577}$, and $\mathbf{0.519}$ for persona prompting (near chance on short video) and $\mathbf{0.610}$, $\mathbf{0.651}$, and $\mathbf{0.651}$ for our PPlug baseline.

\subsection{Comparison Against December 2026 Frontier and Open Models}
\label{sec:frontier}

A natural objection to Section~\ref{sec:head} is model scale: the trained simulators above use a 250M-parameter frozen Flan-T5 backbone. Do modern frontier foundation models close the gap when given the person's static profile, full 32-event time-ordered history, or even an \emph{equal-information} prompt containing prior campaign outcomes?

We evaluate two tiers of modern foundation models directly against PPlug-BV and PPlug-BV$^{+}$ under the same stimulus-rate calibration protocol (each model outputs an integer probability $s\in[0,100]$, clipped to $[1,99]$ and calibrated on the stimulus-rate log-odds $b$ via $\sigma(b+\alpha+\beta\log\frac{s}{100-s})$ with ridge-regularized maximum likelihood on held-out calibration rows):
\begin{enumerate}[leftmargin=1.4em,topsep=1pt,itemsep=1pt]
  \item \textbf{Three open-weight families (24B--35B):} Qwen4 35B, Gemma 4 31B, and Mistral Small 3.2 24B (4-bit builds, evaluated both on the y-stratified frontier split in Table~\ref{tab:frontier} and across all test rows of The Complete Journey and 800 sampled test rows per split of KuaiRand-Pure, where PPlug-BV$^{+}$ separates ahead on 5/5 coupon splits and 4/5 video splits).
  \item \textbf{Five closed frontier models (December 2026):} Claude Opus 5.5, Claude Opus 5, GPT-6.3 Astra, GPT-6.2 Sol, and GPT-6.1 Sol, evaluated on an outcome-stratified 5-split benchmark ($500$ held-out test rows and $250$ calibration rows on coupons; $1{,}500$ held-out test rows and $750$ calibration rows on short video across all five splits).\footnote{Outcome-stratified sampling preserves each split's natural class prevalence ($12.6\%$ test vs.\ $12.8\%$ full on coupons; $18.1\%$ vs.\ $17.8\%$ on short video), with $100$ test and $50$ disjoint-person calibration rows per split on coupons and $300$ test and $150$ calibration rows per split on short video. Pooled 95\% bootstrap intervals cluster by original person ID across splits ($370$ unique households on coupons, $795$ unique users on video).} Every model ran the \emph{32-event behavioral history} prompt (matching plain PPlug-BV's window) on both domains; static \emph{persona prompts} ran on three frontier models on coupons (Claude Opus 5.5, Claude Opus 5, GPT-6.2 Sol) and two on video (Claude Opus 5.5, Claude Opus 5); and on coupon campaigns the three flagships (GPT-6.3 Astra, Claude Opus 5.5, GPT-6.2 Sol) also ran a \emph{matched prior-summary prompt} supplying the same strictly prior per-person campaign and product-purchase summary available to PPlug-BV$^{+}$ (the short-video 32-event prompt already carries full click, play-ratio, and like history).
\end{enumerate}

\begin{table}[t]
\centering
\caption{December 2026 closed frontier models and 24B--35B open models versus PPlug-BV and PPlug-BV$^{+}$ on identical outcome-stratified held-out rows across all five person splits (500 test and 250 calibration rows on coupons; 1{,}500 test and 750 calibration rows on short video, preserving split class prevalence). Loss is held-out log-loss (nats); $\Delta$ is model loss minus PPlug-BV$^{+}$ ($^{*}$ indicates the pooled 95\% bootstrap interval, clustered by original person ID across splits, excludes zero in favor of PPlug-BV$^{+}$). AUC, W-AUC (within-campaign AUC on coupons), and Top (top-tenth response rate, \%) are averaged across splits.}
\label{tab:frontier}
\small
\setlength{\tabcolsep}{3pt}
\resizebox{\linewidth}{!}{%
\begin{tabular}{@{}lccccccccc@{}}
\toprule
 & \multicolumn{5}{c}{The Complete Journey (coupons)} & \multicolumn{4}{c}{KuaiRand-Pure (short video)} \\
Simulator & Loss & $\Delta$ & AUC & W-AUC & Top & Loss & $\Delta$ & AUC & Top \\
\midrule
\multicolumn{10}{@{}l}{\emph{Closed frontier models (December 2026), calibrated on the stimulus rate}} \\
Claude Opus 5.5, persona prompt & $0.3722$ & $+0.0787$$^{*}$ & $0.623$ & $0.551$ & $28.0$ & $0.4588$ & $+0.0437$$^{*}$ & $0.626$ & $34.0$ \\
Claude Opus 5.5, 32-event history & $0.3464$ & $+0.0529$$^{*}$ & $0.752$ & $0.772$ & $44.0$ & $0.4287$ & $+0.0135$$^{*}$ & $0.712$ & $45.3$ \\
Claude Opus 5.5, 32-event + prior record & $0.3437$ & $+0.0502$$^{*}$ & $0.769$ & $0.813$ & $48.0$ & -- & -- & -- & -- \\
Claude Opus 5, persona prompt & $0.3712$ & $+0.0777$$^{*}$ & $0.640$ & $0.587$ & $28.0$ & $0.4640$ & $+0.0488$$^{*}$ & $0.616$ & $30.0$ \\
Claude Opus 5, 32-event history & $0.3646$ & $+0.0710$$^{*}$ & $0.670$ & $0.667$ & $30.0$ & $0.4207$ & $+0.0055$ & $0.729$ & $46.7$ \\
GPT-6.3 Astra, 32-event history & $0.3539$ & $+0.0603$$^{*}$ & $0.721$ & $0.773$ & $38.0$ & $0.4288$ & $+0.0137$$^{*}$ & $0.713$ & $42.7$ \\
GPT-6.3 Astra, 32-event + prior record & $0.3337$ & $+0.0401$$^{*}$ & $0.768$ & $0.833$ & $52.0$ & -- & -- & -- & -- \\
GPT-6.2 Sol, persona prompt & $0.3731$ & $+0.0796$$^{*}$ & $0.620$ & $0.517$ & $24.0$ & -- & -- & -- & -- \\
GPT-6.2 Sol, 32-event history & $0.3444$ & $+0.0509$$^{*}$ & $0.738$ & $0.723$ & $38.0$ & $0.4237$ & $+0.0085$ & $0.723$ & $45.3$ \\
GPT-6.2 Sol, 32-event + prior record & $0.3459$ & $+0.0523$$^{*}$ & $0.775$ & $0.793$ & $46.0$ & -- & -- & -- & -- \\
GPT-6.1 Sol, 32-event history & $0.3482$ & $+0.0547$$^{*}$ & $0.732$ & $0.744$ & $40.0$ & $0.4245$ & $+0.0094$ & $0.723$ & $43.3$ \\
\midrule
\multicolumn{10}{@{}l}{\emph{Open-weight models (24B--35B), 32-event history, same rows}} \\
Qwen4 35B, 32-event history & $0.3618$ & $+0.0682$$^{*}$ & $0.707$ & $0.702$ & $32.0$ & $0.4516$ & $+0.0364$$^{*}$ & $0.655$ & $41.3$ \\
Gemma 4 31B, 32-event history & $0.3568$ & $+0.0633$$^{*}$ & $0.693$ & $0.688$ & $34.0$ & $0.4358$ & $+0.0207$$^{*}$ & $0.690$ & $44.0$ \\
Mistral Small 3.2 24B, 32-event history & $0.3526$ & $+0.0590$$^{*}$ & $0.704$ & $0.654$ & $36.0$ & $0.4427$ & $+0.0275$$^{*}$ & $0.667$ & $46.0$ \\
\midrule
\multicolumn{10}{@{}l}{\emph{Trained baselines and PPlug with behavioral vectors, same rows}} \\
Stimulus rate alone & $0.3713$ & $+0.0778$$^{*}$ & $0.605$ & $0.500$ & $28.0$ & $0.4582$ & $+0.0431$$^{*}$ & $0.625$ & $33.3$ \\
(h) Persona prompt, trained & $0.3463$ & $+0.0527$$^{*}$ & $0.728$ & $0.707$ & $36.0$ & $0.4599$ & $+0.0447$$^{*}$ & $0.619$ & $34.0$ \\
(i) PPlug, trained & $0.3440$ & $+0.0505$$^{*}$ & $0.730$ & $0.720$ & $42.0$ & $0.4361$ & $+0.0210$$^{*}$ & $0.695$ & $46.7$ \\
(j) In-context agent, trained & $0.3208$ & $+0.0273$$^{*}$ & $0.780$ & $0.725$ & $36.0$ & $0.4329$ & $+0.0178$$^{*}$ & $0.703$ & $46.0$ \\
(k) PPlug-BV (plain) & $0.3013$ & $+0.0077$ & $0.814$ & $0.789$ & $56.0$ & $0.4133$ & $-0.0018$ & $0.748$ & $46.0$ \\
(a) + (e$^{+}$), trees & $0.3019$ & $+0.0083$ & $0.823$ & $0.814$ & $54.0$ & $0.4147$ & $-0.0005$ & $0.747$ & $46.0$ \\
(k$^{+}$) PPlug-BV$^{+}$ & $0.2936$ & & $0.837$ & $0.824$ & $54.0$ & $0.4152$ & & $0.745$ & $46.7$ \\
 
\bottomrule
\end{tabular}}
\end{table}

\begin{figure}[tp]
\centering
\includegraphics[width=\linewidth]{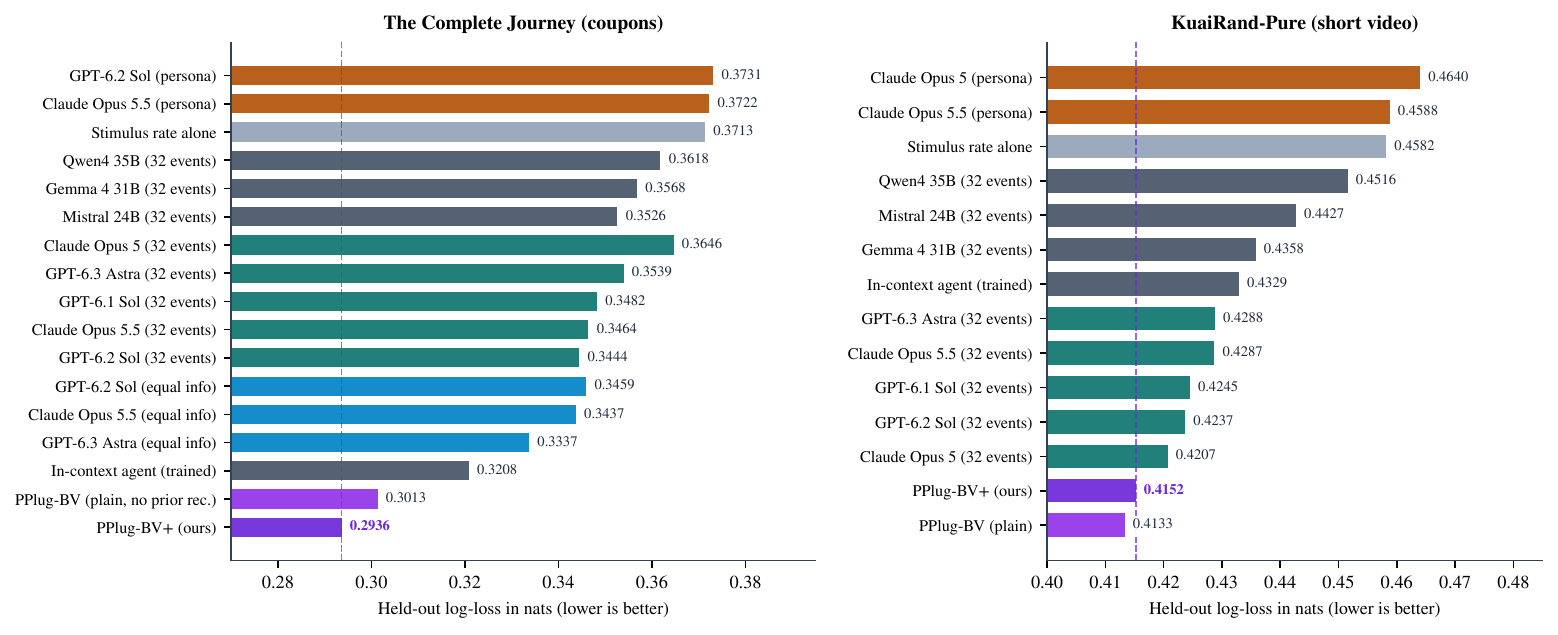}
\caption{December 2026 closed frontier models and 24B--35B open models against PPlug-BV and PPlug-BV$^{+}$ on identical y-stratified held-out rows across all five person splits (500 test rows on coupons, 1{,}500 on short video). Amber: static persona prompts; slate: 24B--35B open models and trained in-context baseline; teal: frontier models with 32-event history; blue: frontier flagships with 32-event history plus prior campaign records (equal information); purple: plain PPlug-BV and PPlug-BV$^{+}$.}
\label{fig:frontier}
\end{figure}

Table~\ref{tab:frontier} and Figure~\ref{fig:frontier} show that our theoretical bounds hold across model scale. First, frontier persona prompting adds no meaningful log-loss gain over the base rate. Given static demographic profiles, Claude Opus 5.5 ($0.3722$ on coupons, $0.4588$ on short video), Claude Opus 5 ($0.3712$, $0.4640$), and GPT-6.2 Sol ($0.3731$ on coupons) match or trail the stimulus rate alone ($0.3713$ and $0.4582$), with within-stimulus coupon AUCs of $0.517$--$0.587$ and top-tenth redemption of $24\%$--$28\%$. Scaling to frontier parameters cannot overcome the descriptor gap of Theorem~\ref{thm:gap}.

Second, 32-event history helps frontier models, yet on coupons every model still trails PPlug-BV and PPlug-BV$^{+}$ with statistical separation, and on short video all five trail in mean log-loss. Adding 32 timed events brings clear gains over persona prompting and puts all five frontier models ahead of the 24B--35B open models on short video ($0.4207$--$0.4288$ vs.\ $0.4358$--$0.4516$) and competitive or ahead on coupons ($0.3444$--$0.3646$ vs.\ $0.3526$--$0.3618$). Yet on coupons every frontier model trails PPlug-BV$^{+}$ ($0.2936$, AUC $0.837$) by $+0.0509$ to $+0.0710$ nats (all five 95\% pooled person-bootstrap intervals exclude zero) and trails plain PPlug-BV ($0.3013$, AUC $0.814$, Top $56\%$) by $0.043$--$0.063$ nats. On short video ($1{,}500$ test rows, $795$ unique users), where the 32-event prompt already carries full click, play-ratio, and like history, all five frontier models trail both PPlug-BV$^{+}$ ($0.4152$, AUC $0.745$) and plain PPlug-BV ($0.4133$, AUC $0.748$) in mean log-loss and AUC ($0.712$--$0.729$), by $0.006$--$0.014$ nats against PPlug-BV$^{+}$: both frontier flagships are statistically separated (GPT-6.3 Astra at $+0.0137$, 95\% CI $[+0.0019,+0.0257]$, and Claude Opus 5.5 at $+0.0135$, 95\% CI $[+0.0026,+0.0240]$, clustered by original person ID), while GPT-6.1 Sol ($+0.0094$, $[-0.0008,+0.0200]$), GPT-6.2 Sol ($+0.0085$, $[-0.0014,+0.0190]$), and Claude Opus 5 ($+0.0055$, $[-0.0044,+0.0153]$) trail in mean with 95\% intervals including zero.

Third, matched prior-summary prompts do not close the log-loss or overall AUC gap. Handing the three flagship models the same strictly prior campaign and product-purchase summary improves coupon discrimination noticeably: GPT-6.3 Astra reaches $0.3337$ (AUC $0.768$, Top $52\%$, and a strong within-campaign AUC of $0.833$ slightly above PPlug-BV$^{+}$'s $0.824$), Claude Opus 5.5 reaches $0.3437$ (AUC $0.769$, W-AUC $0.813$, Top $48\%$), and GPT-6.2 Sol rises to AUC $0.775$ (W-AUC $0.793$, Top $46\%$, though with a slightly higher log-loss of $0.3459$ vs.\ $0.3444$ after 50-row per-split calibration). Even with matched history and prior-summary inputs, all three flagships remain statistically separated behind PPlug-BV$^{+}$ in log-loss by $+0.0401$ to $+0.0523$ nats and trail in overall AUC by $6.2$--$6.9$ points, as well as trailing plain PPlug-BV ($0.3013$, AUC $0.814$) despite plain PPlug-BV receiving no campaign-specific prior record.

Why do structured numeric vectors outperform serialized text logs here? Reading 32 events in raw text requires a frozen frontier model to integrate event frequencies, recency decay, and probability calibration implicitly across hundreds of tokens. A multi-scale behavioral vector encodes those statistics explicitly, supporting $O(1)$ recursive updates in~\eqref{eq:vector} and delivering lower log-loss and higher overall AUC without re-reading serialized history tokens on every request.

\section{Implications for Behavioral Simulation and Conclusion}
\label{sec:conclusion}

Our theoretical bounds and empirical results carry four practical lessons for building behavioral simulators. First, represent individuals by time-ordered behavior and keep it current. Static demographics, synthetic demographic populations, and one-time interview snapshots leave $\MI(Y;H_t\mid X,Z)$ unrecoverable; in our retail experiments, freezing the behavioral vector 30 days before prediction reduced its measured log-loss gain by $21\%$--$31\%$. Maintaining a per-person behavioral vector updated recursively as new events arrive directly addresses this representation gap at constant update cost. Second, decouple the person representation from the reader. Keeping the behavioral vector external to the language model, following PPlug's modular boundary, lets teams pair the same per-person representation with fast tabular readouts on structured targets or frozen language models when free-text interaction is needed, without re-encoding history on every call.

Third, evaluate who responds within each stimulus. Aggregate calibration is a necessary floor, not proof of individual fidelity; simulation benchmarks should report top- and bottom-decile realized response rates and within-stimulus ranking AUC on held-out people, compared against a plain tabular model on identical inputs. Fourth, separate exploratory research from production decisions. Descriptor-only and prompt-based simulators remain useful for rapid qualitative exploration when directional population averages suffice, whereas targeting, retention, pricing, and resource allocation require conditioning on continuously updated behavioral histories.

\paragraph{Scope, confidentiality, and active directions.}
Three design boundaries set the scope of this release. First, we disclose a public research reference architecture and selected experimental settings, while production feature definitions, decay and attention parameter values, optimization procedures, and serving implementations remain confidential; internal sensitivity checks confirm that halving or doubling every time scale shifts held-out log-loss by at most $0.0051$ nats; the gain comes from the time-aware behavioral-vector structure rather than tuned constants. Second, our evaluation intentionally uses public business logs (coupons, randomized messaging, and short video, including unseen videos) so external researchers can independently verify the behavioral representation gap across static-persona, time-agnostic, and frontier-LLM baselines on public data without relying on proprietary customer records; extending these vectors to open-ended, novel-in-kind counterfactual stimuli remains open. Third, on the randomized X5 campaign every model recovers the aggregate treatment effect ($0.026$--$0.037$ against measured $0.033$), and separating individual response propensity from heterogeneous causal lift defines a distinct causal-inference layer built directly on top of the same behavioral-vector foundation.

\paragraph{Conclusion.}
Behavioral simulation has focused on scaling language models, tuning prompts, and enlarging synthetic samples while holding the person representation fixed. Every result in this paper points to the same boundary: when a simulator represents a person through a static profile or an unordered text pool, larger models and larger samples cannot recover who will act. Given demographics alone, December 2026 frontier models match the base rate on held-out decisions; on coupons, even when supplied with 32 timed events and matched prior summaries, they still trail in held-out log-loss and overall AUC behind a 250M-parameter reader paired with a structured, time-aware behavioral vector.

Individual accuracy in simulation is governed by representation. Decoupling the person from the reader and maintaining a continuously updated, multi-scale behavioral vector closes the gap left open by static personas and stateless prompts. On real retail logs, time-ordered behavior carries six to nine times the predictive signal of static descriptions and raises top-tenth coupon redemption from $31\%$ under persona prompting to $50\%$ under PPlug-BV$^{+}$. Because the representation sits outside the model weights, the reader stays interchangeable across production settings: fast tabular models for fixed structured targets, frozen language models for natural-language interfaces, or the TL-Twin family~\citep{das2026posterior} where distributional fidelity governs the operating point. Matching a population average is easy; even a calibrated base-rate model does it. A behavioral simulator earns trust in real decisions when it predicts which individuals will respond, and that requires representing people by what they actually do over time.

\bibliographystyle{abbrvnat}
\bibliography{references}

\clearpage
\appendix

\section{Proofs}
\label{app:proofs}

\begin{proof}[Proof of Lemma~\ref{lem:decomp}]
For any Markov kernel $q(\cdot\mid x,s)$, adding and subtracting $\log P_{Y\mid X,S}(Y\mid X,S)$ yields
\[
L(q;S)=\E\big[-\log q(Y\mid X,S)\big]
=\Ent(Y\mid X,S)+\E\big[\KL\big(P_{Y\mid X,S}\,\big\|\,q(\cdot\mid X,S)\big)\big].
\]
By the chain rule for conditional entropy,
\[
\Ent(Y\mid X,S)=\Ent(Y\mid X,S,Z,H_t)+\MI(Y;Z,H_t\mid X,S).
\]
Because $S=\varphi(X,Z,H_t,\xi)$ with exogenous noise $\xi\perp(X,Y,Z,H_t)$, $Y$ is conditionally independent of $S$ given $(X,Z,H_t)$, so $\Ent(Y\mid X,S,Z,H_t)=\Ent(Y\mid X,Z,H_t)$, which completes~\eqref{eq:decomp}.
\end{proof}

\vspace{6pt}
\begin{proof}[Proof of Theorem~\ref{thm:gap}]
Let $S=\varphi(X,Z,\xi)$ be descriptor-only. Non-negativity of KL divergence in~\eqref{eq:decomp} yields $L(q;S)\ge\Ent(Y\mid X,S)$. Since $S$ is measurable in $(X,Z,\xi)$ with $\xi\perp(X,Y,Z)$, conditioning reduces entropy:
\[
\Ent(Y\mid X,S)\;\ge\;\Ent(Y\mid X,Z,\xi)\;=\;\Ent(Y\mid X,Z)\;=\;\Ent(Y\mid X,Z,H_t)+\MI(Y;H_t\mid X,Z).
\]
For the error floor, let $P_e=\Prob(\hat y(X,S)\ne Y)$. If $P_e\ge 1-1/K$, the desired bound holds trivially because $\Phi_K^{-1}([0,\log K])=[0,1-1/K]$. Otherwise $P_e\le 1-1/K$, and Fano's inequality~\citep{cover2006} yields
\[
\Ent(Y\mid X,Z)\;\le\;\Ent(Y\mid X,S)\;\le\;\Ent\big(Y\mid\hat y(X,S)\big)\;\le\;\Phi_K(P_e);
\]
inverting the strictly increasing $\Phi_K$ on $[0,1-1/K]$ gives $P_e\ge\Phi_K^{-1}(\Ent(Y\mid X,Z,H_t)+\Delta_{\mathrm{desc}})$.

Finally, for $N$-sample aggregation, let $O=(Z_1,\dots,Z_N)$ lie in a standard Borel space and let $W=g(X,Z,O)$. Because $O\perp(Y,H_t)\mid(X,Z)$, on an extended probability space there exist $\xi\sim\mathrm{Unif}[0,1]$ independent of $(X,Y,Z,H_t)$ and a measurable map $\psi$ with $O=\psi(X,Z,\xi)$ almost surely; hence $W$ remains descriptor-only.
\end{proof}

\vspace{6pt}
\begin{proof}[Proof of Proposition~\ref{prop:blind}]
Averaging over the exogenous noise $\xi$ defines a Markov kernel $\bar q(\cdot\mid x,z)=\E[q(\cdot\mid x,\varphi(x,z,\xi))]$, so for each segment $G_k$ and fixed stimulus $x$,
\[
Q_{G_k}(\cdot\mid x)=\int\bar q(\cdot\mid x,z)\,P_{Z\mid G_k,X=x}(dz).
\]
Applying the data-processing inequality for total variation under the common kernel $\bar q(\cdot\mid x,\cdot)$ gives
\[
\TV\big(Q_{G_1}(\cdot\mid x),Q_{G_2}(\cdot\mid x)\big)\;\le\;\TV\big(P_{Z\mid G_1,X=x},P_{Z\mid G_2,X=x}\big). \qedhere
\]
\end{proof}

\vspace{6pt}
\begin{proof}[Proof of Theorem~\ref{thm:modal}]
\begin{enumerate}[leftmargin=1.8em,topsep=3pt,itemsep=4pt,label=(\roman*)]
  \item For distributions on $\R$, the 1-Wasserstein distance equals the $L^1$ distance between CDFs:
  \[
  \Wone(\delta_m,P)=\int_{-\infty}^{\infty}\big|F_P(x)-\mathbf 1\{x\ge m\}\big|\,dx=\E_P|Y-m|,
  \]
  which is minimized at any median of $P$, yielding $\Wone(\delta_m,P)\ge\MAD(P)$.
  \item Let $N_y$ count draws equal to $y$ among $k$ i.i.d.\ draws from $q$. For any $y\ne m_q$, $N_{m_q}-N_y$ is a sum of $k$ i.i.d.\ random variables taking values in $[-1,1]$, each with mean at least $\gamma$ (so the sum has mean at least $k\gamma$). Applying Hoeffding's inequality~\citep{hoeffding1963} and a union bound over the $K-1$ alternatives yields
  \[
  \Prob(\hat Y_k\ne m_q)\;\le\;(K-1)\,e^{-k\gamma^2/2}.
  \]
  Since $\Wone(\mathrm{Law}(\hat Y_k),\delta_{m_q})=\E|\hat Y_k-m_q|\le D\,\Prob(\hat Y_k\ne m_q)$, the triangle inequality implies
  \[
  \big|\Wone\big(\mathrm{Law}(\hat Y_k),P\big)-\E_P|Y-m_q|\big|\;\le\;D\,(K-1)\,e^{-k\gamma^2/2},
  \]
  which yields the stated lower bound and limit as $k\to\infty$. \qedhere
\end{enumerate}
\end{proof}

\vspace{6pt}
\begin{proof}[Proof of Theorem~\ref{thm:drift}, Corollary~\ref{cor:stale}, and Corollary~\ref{cor:attn}]
\begin{enumerate}[leftmargin=1.8em,topsep=3pt,itemsep=5pt,label=(\roman*)]
  \item Expanding $\theta_t-\theta_{t-j}=\sum_{i=0}^{j-1}w_{t-i}$ writes the one-step prediction error of the uniform pool $\bar y_n$ as
  \[
  \theta_{t+1}-\bar y_n
  =w_{t+1}+\sum_{i=0}^{n-2}\frac{n-1-i}{n}\,w_{t-i}-\frac1n\sum_{j=0}^{n-1}v_{t-j}.
  \]
  By mutual independence of all process and observation noise terms,
  \[
  \MSE_{\mathrm{pool}}(n)
  =\sw+\frac{\sw}{n^2}\sum_{i=1}^{n-1}i^2+\frac{\sv}{n}
  =\sw\!\left(\frac12+\frac{n}{3}+\frac{1}{6n}\right)+\frac{\sv}{n}.
  \]
  \item For the linear-Gaussian model~\eqref{eq:ssm}, the Kalman error-variance recursion $\Sigma\mapsto\Sigma\sv/(\Sigma+\sv)+\sw$ has the unique positive fixed point and stationary gain~\citep{kalman1960,muth1960}
  \[
  \Sigma=\frac{\sw}{2}\!\left(1+\sqrt{1+\frac{4}{\rho}}\right),
  \qquad
  \kappa=\frac{\Sigma}{\Sigma+\sv}=\frac{1}{2}\!\left(\sqrt{\rho^2+4\rho}-\rho\right).
  \]
  The error $e_t=\theta_{t+1}-\mu_t$ satisfies $e_t=(1-\kappa)e_{t-1}+w_{t+1}-\kappa v_t$, giving $\E e_t^2\to(\sw+\kappa^2\sv)/(2\kappa-\kappa^2)=\Sigma$. Any fixed-weight linear predictor whose weights sum to one has error independent of $\theta_0$; taking $\theta_0\sim\mathcal N(0,\Sigma-\sw)$ makes $\Sigma$ the Bayes risk at every $t$, bounding every such predictor below by $\Sigma$.
  \item Minimizing $\MSE_{\mathrm{pool}}(n)$ over real $n\ge 1$ gives $n_\star^2=\tfrac12+3/\rho$ (for $\rho\le 6$) and minimum value
  \[
  \MSE_{\mathrm{pool}}(n_\star)=\sw\!\left(\frac12+2\sqrt{\frac{1}{18}+\frac{1}{3\rho}}\right)\sim\frac{2}{\sqrt{3}}\,\sigma_w\sigma_v
  \qquad (\rho\to 0),
  \]
  with integer rounding error $O(\rho\sigma_w\sigma_v)$, whereas $\MSE_{\mathrm{rec}}\sim\sigma_w\sigma_v$.
  \item Fix $t\ge n$, write $y=(y_{t-n+1},\dots,y_t)$ and $R(y)=(y_t,\dots,y_{t-n+1})$, and define the shifted sequences $\check y_j=y_{t-n+j}-\theta_{t-n+1}=\sum_{k=2}^j w_{t-n+k}+v_{t-n+j}$ and $\tilde y_j=y_{t+1-j}-\theta_t=\sum_{k=2}^j(-w_{t+2-k})+v_{t+1-j}$ for $j=1,\dots,n$ (empty sums zero). Because the increments $w_k\sim\mathcal N(0,\sw)$ and observation errors $v_j\sim\mathcal N(0,\sv)$ are independent and symmetric about zero, relabeling $\tilde w_k=-w_{t+2-k}$ and $\tilde v_j=v_{t+1-j}$ yields $\tilde y\stackrel{d}{=}\check y$. By shift-equivariance and time-reversal invariance of $f$,
  \[
  \hat\theta(y)-\theta_t=f(y-\theta_t\mathbf 1)=f\big(R(y-\theta_t\mathbf 1)\big)=f(\tilde y)\;\stackrel{d}{=}\;f(\check y)=f(y-\theta_{t-n+1}\mathbf 1)=\hat\theta(y)-\theta_{t-n+1},
  \]
  so $\E(\theta_t-\hat\theta)^2=\E(\theta_{t-n+1}-\hat\theta)^2$. If infinite the bound is trivial; otherwise $(a-c)^2+(b-c)^2\ge\tfrac12(a-b)^2$ gives
  \[
  \E(\theta_t-\hat\theta)^2=\frac12\E\big[(\theta_t-\hat\theta)^2+(\theta_{t-n+1}-\hat\theta)^2\big]\ge\frac14\E(\theta_t-\theta_{t-n+1})^2=\frac{n-1}{4}\,\sw.
  \]
  Since $\theta_{t+1}=\theta_t+w_{t+1}$ with $w_{t+1}\perp(\theta_t,y)$ and $\E w_{t+1}=0$, we obtain $\E(\theta_{t+1}-\hat\theta)^2=\sw+\E(\theta_t-\hat\theta)^2\ge\tfrac{n+3}{4}\sw$.
  \item[\textit{(Cor.~\ref{cor:stale})}] Decomposing $\theta_{t_0+\tau}-\hat\theta=(\theta_{t_0}-\hat\theta)+\sum_{i=1}^\tau w_{t_0+i}$ and using independence of future drift increments from $(\theta_{t_0},\hat\theta)$ directly gives $\E(\theta_{t_0+\tau}-\hat\theta)^2=\epsilon_0^2+\tau\sw$.
  \item[\textit{(Cor.~\ref{cor:attn})}] Because $(\theta_1,\dots,\theta_n)$ is a stationary Gaussian AR(1) chain with $\mathrm{Cov}(\theta_i,\theta_j)=\sigma_\theta^2\phi^{|i-j|}$, time reversal preserves the joint law of $(y_1,\dots,y_n,\theta_1,\theta_n)$ and $(y_n,\dots,y_1,\theta_n,\theta_1)$. For any $x\perp(y,\theta)$ and time-reversal-invariant $\hat\theta=f(x,y)$, set $\tilde\theta=\hat\theta/\phi$ (also time-reversal-invariant). Then $\E(\theta_n-\tilde\theta)^2=\E(\theta_1-\tilde\theta)^2\ge\tfrac14\E(\theta_n-\theta_1)^2=\tfrac12\sigma_\theta^2(1-\phi^{n-1})$. Since $w_{n+1}\perp(\theta_n,x,y)$,
  \[
  \E(\theta_{n+1}-\hat\theta)^2=\sw+\phi^2\E(\theta_n-\tilde\theta)^2\ge\sw+\frac{\phi^2(1-\phi^{n-1})}{2(1-\phi^2)}\,\sw.
  \]
  For the stationary AR(1) Kalman filter, the error variance $\Sigma(\phi)$ solves
  \[
  \Sigma(\phi)=\phi^2\,\frac{\Sigma(\phi)\,\sv}{\Sigma(\phi)+\sv}+\sw,
  \]
  which is strictly increasing in $\phi\in[0,1]$ and therefore satisfies $\Sigma(\phi)\le\Sigma(1)=\MSE_{\mathrm{rec}}$ independently of $n$. \qedhere
\end{enumerate}
\end{proof}

\vspace{6pt}
\begin{proof}[Proof of Theorem~\ref{thm:belief}]
Under Assumption~\ref{ass:hmm}, $x_t\perp\theta_t\mid(Z,H_{t-1})$, so Bayes' rule expresses the updated posterior as a fixed map $U(b_{t-1},e_t)$:
\[
b_t(A)\;\propto\;\int_\Theta b_{t-1}(d\theta)\int_A p(y_t\mid x_t,\theta')\,T(d\theta'\mid\theta).
\]
Therefore, the predictive law for the next response satisfies
\[
\Prob(Y_{t+1}=y\mid X_{t+1}=x,Z,H_t)=\int_\Theta b_t(d\theta)\int_\Theta p(y\mid x,\theta')\,T(d\theta'\mid\theta),
\]
which depends on $(Z,H_t)$ only through $b_t$~\citep{astrom1965}, so $\MI(Y_{t+1};Z,H_t\mid X_{t+1},b_t)=0$.
\end{proof}

\vspace{6pt}
\begin{proof}[Proof of Proposition~\ref{prop:multiscale}]
\begin{enumerate}[leftmargin=1.8em,topsep=3pt,itemsep=5pt,label=(\roman*)]
  \item Under~\eqref{eq:ssm} with regular spacing $\delta>0$, unrolling the stationary Kalman recursion $\mu_t=(1-\kappa)\mu_{t-1}+\kappa y_t$ yields $\mu_t=\kappa\sum_{k=0}^\infty(1-\kappa)^k y_{t-k}$, which coincides with the infinite-history limit of $A_j(t)/c_j(t)$ when $e^{-\delta/\tau_j}=1-\kappa$, i.e.\ $\tau_j=-\delta/\log(1-\kappa)$. For a natural exponential-family likelihood $p(y_s\mid\theta)=h(y_s)\exp(\eta(\theta)^\top v_s-A(\eta(\theta)))$ and conjugate density $\pi_{s-1}(\theta)\propto\exp(\eta(\theta)^\top A_j(t_{s-1})-c_j(t_{s-1})A(\eta(\theta)))$, geometric likelihood discounting with factor $\lambda_j=e^{-(t_s-t_{s-1})/\tau_j}$ replaces the prior with $\pi_{s-1}(\theta)^{\lambda_j}$; multiplying by $p(y_s\mid\theta)$ yields
  \[
  \pi_s(\theta)\propto\exp\!\Big(\eta(\theta)^\top\big(\lambda_j A_j(t_{s-1})+v_s\big)-\big(\lambda_j c_j(t_{s-1})+1\big)A(\eta(\theta))\Big),
  \]
  recovering the recursive update~\eqref{eq:vector} (and discounting by $e^{-(t-t_{\mathrm{last}})/\tau_j}$ at query time $t$).
  \item From $(\kappa^\star)^2+\rho\kappa^\star=\rho$, we obtain $\rho=(\kappa^\star)^2/(1-\kappa^\star)$, so $\MSE(\kappa^\star)/\sv=\kappa^\star/(1-\kappa^\star)$. For any $\kappa\in(0,1]$, $\MSE(\kappa)/\sv=(\rho+\kappa^2)/(\kappa(2-\kappa))$, giving
  \[
  \frac{\MSE(\kappa)}{\MSE(\kappa^\star)}-1
  =\frac{\frac{(\kappa^\star)^2}{1-\kappa^\star}+\kappa^2}{\kappa(2-\kappa)}\cdot\frac{1-\kappa^\star}{\kappa^\star}-1
  =\frac{\kappa^\star+\frac{1-\kappa^\star}{\kappa^\star}\kappa^2-\kappa(2-\kappa)}{\kappa(2-\kappa)}
  =\frac{(\kappa-\kappa^\star)^2}{\kappa\,\kappa^\star\,(2-\kappa)},
  \]
  proving~\eqref{eq:gainratio}. If $\kappa^\star\in[\kappa_1,\kappa_J]$ with $\kappa_{j+1}/\kappa_j\le r$, the nearest geometric neighbor satisfies $u=\kappa_j/\kappa^\star\in[r^{-1/2},r^{1/2}]$. Because $u\mapsto u+u^{-1}$ is convex on $(0,\infty)$ and symmetric under $u\mapsto u^{-1}$, $(u-1)^2/u=u+u^{-1}-2\le\sqrt{r}+r^{-1/2}-2$. Since $2-\kappa_j\ge 1$,~\eqref{eq:gainratio} implies~\eqref{eq:multiscale}. \qedhere
\end{enumerate}
\end{proof}

\vspace{6pt}
\begin{proof}[Proof of Proposition~\ref{prop:saturation} and~\eqref{eq:infobound}]
Let $y^\star\in\arg\max_y P(y\mid x,s)$. Pointwise, $\max_y P(y\mid x,s)-\max_y P(y\mid x)\le\TV(P_{Y\mid x,s},P_{Y\mid x})$. More generally, for any bounded utility $u(a,y)\in[0,1]$,
\[
\sup_a\E_P[u(a,Y)]-\sup_a\E_Q[u(a,Y)]\;\le\;\sup_a\big|\E_P[u(a,Y)]-\E_Q[u(a,Y)]\big|\;\le\;\TV(P,Q).
\]
Applying Pinsker's and Jensen's inequalities yields
\[
A(S)-A_0\;\le\;\E\!\left[\sqrt{\tfrac12\,\KL\big(P_{Y\mid X,S}\,\big\|\,P_{Y\mid X}\big)}\right]\;\le\;\sqrt{\tfrac12\,\MI(Y;S\mid X)},
\]
with the identical bound for the bounded-utility gap.
For~\eqref{eq:infobound}, with $q>0$ and population $r(y\mid x)=\E[q(y\mid X,S)\mid X=x]$, joint convexity of KL divergence gives $\E[\KL(P_{Y\mid X}\|r(\cdot\mid X))]\le\E[\KL(P_{Y\mid X,S}\|q(\cdot\mid X,S))]$. Adding and subtracting the true conditional log-probabilities therefore yields
\[
\E\!\left[\log\frac{q(Y\mid X,S)}{r(Y\mid X)}\right]
=\MI(Y;S\mid X)-\E\big[\KL(P_{Y\mid X,S}\|q)\big]+\E\big[\KL(P_{Y\mid X}\|r)\big]
\;\le\;\MI(Y;S\mid X). \qedhere
\]
\end{proof}

\clearpage
\section{Descriptor-Only Plateau and LaMP PPlug Reproduction}
\label{app:plateau}

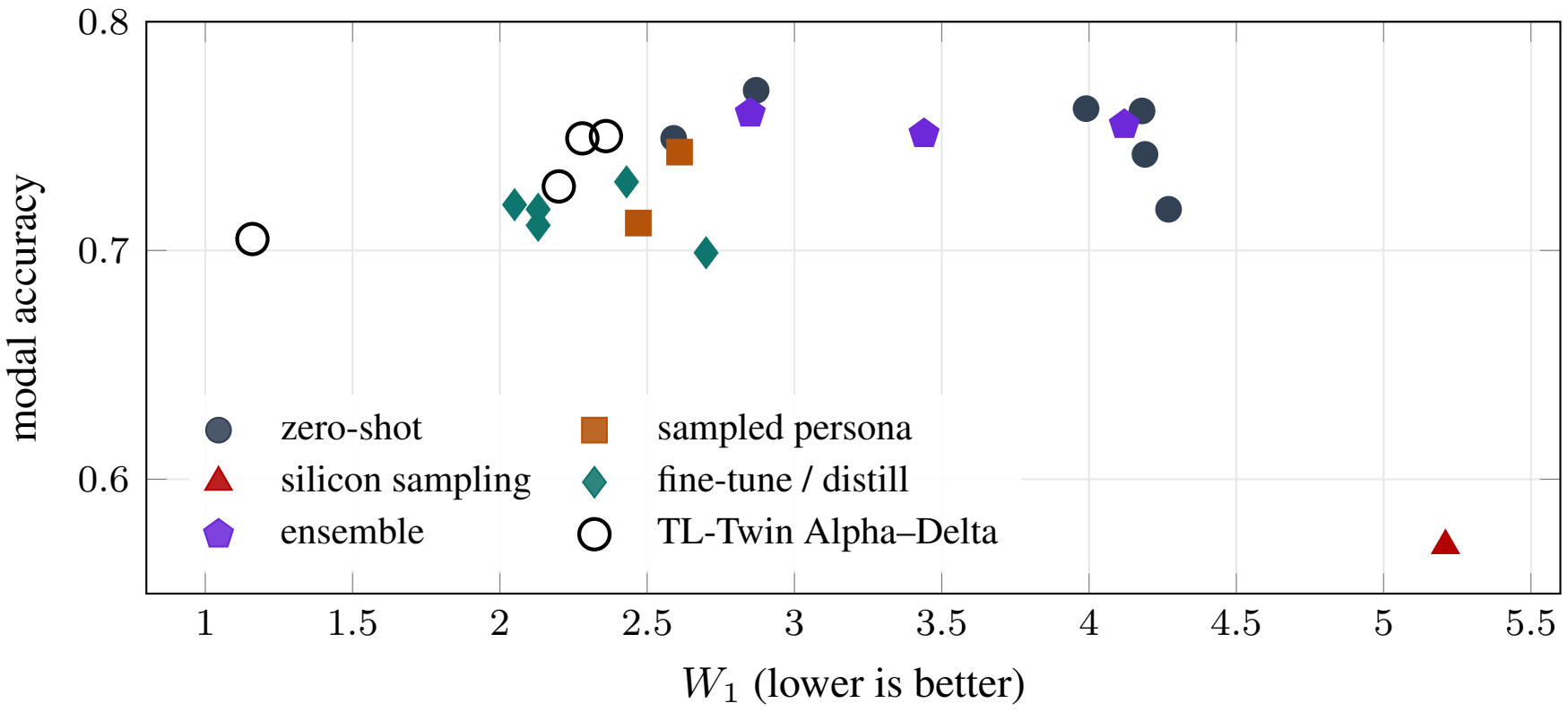
\begin{figure}[htbp]
\centering
\begin{tikzpicture}
\begin{axis}[
  width=0.86\linewidth,height=5.8cm,
  xlabel={$\Wone$ (lower is better)},
  ylabel={modal accuracy},
  xmin=0.8,xmax=5.6,ymin=0.55,ymax=0.80,
  legend style={font=\footnotesize,at={(0.03,0.04)},anchor=south west,draw=none,fill=white,fill opacity=0.88,text opacity=1,column sep=8pt},
  legend columns=2,
  legend cell align=left,
  tick label style={font=\footnotesize},label style={font=\small},
  grid=major,grid style={gray!18}]
\addplot[only marks,mark=*,mark size=2.6pt,tlslate] coordinates {(2.87,0.770)(3.99,0.762)(4.18,0.761)(2.59,0.749)(4.19,0.742)(4.27,0.718)};
\addlegendentry{zero-shot}
\addplot[only marks,mark=square*,mark size=2.6pt,tlamber] coordinates {(2.61,0.743)(2.47,0.712)};
\addlegendentry{sampled persona}
\addplot[only marks,mark=triangle*,mark size=3.2pt,red!70!black] coordinates {(5.21,0.571)};
\addlegendentry{silicon sampling}
\addplot[only marks,mark=diamond*,mark size=3.2pt,tlteal] coordinates {(2.13,0.711)(2.43,0.730)(2.05,0.720)(2.13,0.718)(2.70,0.699)};
\addlegendentry{fine-tune / distill}
\addplot[only marks,mark=pentagon*,mark size=3.2pt,tlpurple] coordinates {(2.85,0.760)(3.44,0.751)(4.12,0.755)};
\addlegendentry{ensemble}
\addplot[only marks,mark=o,mark size=3.2pt,black,thick] coordinates {(1.16,0.705)(2.20,0.728)(2.28,0.749)(2.36,0.750)};
\addlegendentry{TL-Twin Alpha--Delta}
\end{axis}
\end{tikzpicture}
\caption{Descriptor-only benchmark across six simulator classes ($n=226$). Every TL-Twin operating point (Alpha--Delta) beats every compared frontier LLM in distributional fidelity ($\Wone=1.16$--$2.36$ vs.\ $2.59$--$4.19$ zero-shot and $2.47$--$2.61$ sampled-persona), while TL-Twin Delta ($0.750$) and Gamma ($0.749$) match frontier modal accuracy. Because static profiles omit individual history, moving beyond the static-profile information floor requires time-ordered behavioral vectors.}
\label{fig:plateau}
\end{figure}

Table~\ref{tab:plateau} and Figure~\ref{fig:plateau} report representative configurations from our 72-system social-science benchmark (226 held-out items from 20 test studies of~\citet{kolluri2025}, using the evaluation protocol of~\citet{das2026posterior}, alongside a separate $N=20$ silicon-sampling run). Across all 72 systems, modal accuracy spans $0.688$ to $0.771$ (median pairwise difference $0.020$). Table~\ref{tab:lamp_survey} summarizes our reproduction of PPlug with frozen encoders (\texttt{bge-base-en-v1.5} + frozen Flan-T5, 3 epochs) on the LaMP time-based split~\citep{salemi2023lamp} alongside person-representation gains of at most $0.009$ nats (negative for demographics alone) on Twin-2K-500~\citep{twin2k2025} and the full social-science corpus.

\begin{table}[htbp]
\centering
\caption{Representative configurations from six simulator classes on the 226-example descriptor-only benchmark (higher modal accuracy and lower $\Wone$ are better). Frontier zero-shot rows and the TL-Twin family (Alpha, Beta, Gamma, Delta) are from~\citet{das2026posterior}.}
\label{tab:plateau}
\small
\setlength{\tabcolsep}{4pt}
\resizebox{\linewidth}{!}{%
\begin{tabular}{@{}llcc|llcc@{}}
\toprule
Class & Configuration & Acc. & $\Wone$ & Class & Configuration & Acc. & $\Wone$ \\
\midrule
Reference & Uniform random & $0.608$ & $67.17$ & Supervised & LoRA r=128 (3,750 steps) & $0.711$ & $2.13$ \\
 & Demographic mean & $0.479$ & $24.44$ & fine-tune & LoRA r=128 (cumulative) & $0.730$ & $2.43$ \\
Zero-shot & Claude Opus 4.7 & $0.770$ & $2.87$ & Distill & One teacher & $0.720$ & $2.05$ \\
 & GPT-5.5 & $0.762$ & $3.99$ & & Two teachers, voted & $0.718$ & $2.13$ \\
 & Claude Opus 4.6 & $0.761$ & $4.18$ & & Template rationales & $0.699$ & $2.70$ \\
 & GPT-5.4 & $0.749$ & $2.59$ & Ensemble & 4-way & $0.760$ & $2.85$ \\
 & Gemini 3.1 Pro & $0.742$ & $4.19$ & & 5-way & $0.751$ & $3.44$ \\
 & Open-weight 27B & $0.718$ & $4.27$ & & 7-way & $0.755$ & $4.12$ \\
Sampled & Claude Opus 4.7 & $0.743$ & $2.61$ & TL-Twin & TL-Twin Alpha & $0.705$ & $\mathbf{1.16}$ \\
persona & GPT-5.5 & $0.712$ & $2.47$ & family & TL-Twin Beta & $0.728$ & $2.20$ \\
Silicon & Claude Opus 4.7 ($N=20$) & $0.571$ & $5.21$ & & TL-Twin Gamma & $0.749$ & $2.28$ \\
 & & & & & TL-Twin Delta & $0.750$ & $2.36$ \\
\bottomrule
\end{tabular}}
\end{table}

\clearpage
\begin{table}[t]
\centering
\caption{\textbf{Left:} PPlug reproduction with frozen encoders on the LaMP time-based split (\texttt{bge-base-en-v1.5} + frozen Flan-T5, 3 epochs). \textbf{Right:} Person-representation log-loss gains on two survey corpora (at most $0.009$ nats; negative for demographics alone).}
\label{tab:lamp_survey}
\small
\begin{minipage}[t]{0.47\linewidth}
\centering
\begin{tabular}{@{}lcc@{}}
\toprule
\multicolumn{3}{@{}l}{\textbf{PPlug on LaMP time split}} \\
Task & Metric & Result \\
\midrule
LaMP-1 (citations) & Acc. & $0.686$ \\
LaMP-2 (movies) & Acc./F1 & $0.561 / 0.490$ \\
LaMP-3 (ratings) & MAE/RMSE & $0.234 / 0.536$ \\
\bottomrule
\end{tabular}
\end{minipage}\hfill
\begin{minipage}[t]{0.49\linewidth}
\centering
\begin{tabular}{@{}lcc@{}}
\toprule
\multicolumn{3}{@{}l}{\textbf{Survey corpora person gain (nats)}} \\
Dataset & Rep. & Gain \\
\midrule
Twin-2K-500 & Earlier ans. & $+0.009$ \\
Social-sci. corpus & Demog. & $-0.108$ \\
Social-sci. (ctrl.) & Earlier ans. & $+0.009$ \\
\bottomrule
\end{tabular}
\end{minipage}
\end{table}

Table~\ref{tab:lamp_survey} summarizes two findings that motivate the main study: PPlug works well for text personalization with frozen encoders, yet on static survey corpora even earlier survey answers add under $0.01$ nats over stimulus base rates. Measuring individual-level fidelity therefore requires evaluating on time-ordered behavioral logs paired with real decisions (Section~\ref{sec:experiments}).

\end{document}